\pdfoutput=1
\documentclass[11pt]{article}

\usepackage[preprint]{acl}

\usepackage{times}
\usepackage{latexsym}
\usepackage[T1]{fontenc}
\usepackage[utf8]{inputenc}
\usepackage{microtype}
\usepackage{inconsolata}

\usepackage{graphicx}
\usepackage{booktabs}
\usepackage{multirow}
\usepackage{makecell}
\usepackage{array}
\usepackage{amsfonts,amsmath,amssymb}
\usepackage{subcaption}
\usepackage{xcolor}
\usepackage{colortbl}

\title{Prefill-Only Inference-Cost Attacks and Defenses in Reasoning RAG \\ via Conflict-Induced Hesitation}

\author{
  Chengliang Liu \quad Liang-Bo Ning \quad Wenqi Fan\thanks{\,Corresponding author.} \quad Qing Li \\
  The Hong Kong Polytechnic University \\
  \texttt{cl.liu99@foxmail.com} \quad \texttt{BigLemon1123@gmail.com} \\
  \texttt{wenqifan03@gmail.com} \quad \texttt{csqli@comp.polyu.edu.hk}
}

\begin{document}
\maketitle

\begin{abstract}
Retrieval-Augmented Generation (RAG) enables reasoning language models to answer knowledge-intensive queries, but it also introduces an inference-cost attack surface in which a single injected passage induces excessively long chains of thought. Existing stealthy cost attacks optimize passages by decoding full responses during reward evaluation, coupling training time directly to output length. We investigate whether signals of extended reasoning can instead be read from prefill activations before decoding begins. From length-matched factual-contradiction and deliberative-style contrasts on an open-weight proxy model, we extract two nearly orthogonal \emph{Conflict-Induced Hesitation} (CIH) directions. Positive steering along these directions expands response length on held-out reasoning queries, and their prefill projections correlate with clean-relative output-length shifts across five unseen frontier target models without length supervision. Our attack method, Hesitation-Aware RAG Poisoning (\textsc{HARP}), uses this prefill signal as a surrogate reward, accelerating reward scoring by $106.6\times$ and full reinforcement learning by $5.69\times$ while matching a decoded-reward baseline in cost amplification and answer accuracy. Our defense, \textsc{CIH-Shield}, applies the same frozen directions with benign-calibrated thresholds to screen retrieved contexts in $95$\,ms and isolate flagged passages. It reduces excess output cost by $23\%$--$46\%$ under overt cost and answer-poisoning attacks, and by $5.6\%$--$10.4\%$ under covert RL attacks.
\end{abstract}

%!TEX root = acl_latex.tex
\section{Introduction}
\label{sec:intro}

Retrieval-Augmented Generation (RAG) enables reasoning large language models (LLMs) to answer knowledge-intensive questions in open-domain question answering (QA) and enterprise search~\citep{fan2024survey,patel2024llmpower,niu2026tokenpowerbench}. Unlike standard instruction-tuned models, reasoning LLMs generate variable-length chains of thought before producing a final answer. When retrieved documents contain fluent but conflicting claims (for instance, two reference passages giving different dates or outcomes for the same event), a reasoning model often spends hundreds of extra tokens cross-checking evidence and trying to resolve the contradiction. Because autoregressive decoding accounts for most serving compute and API billing, shared retrieval corpora create an economic attack surface: injecting a single adversarial passage can push a model into excessively long reasoning chains without altering the user query~\citep{liu2026inference}, extending single-prompt inference-cost attacks~\citep{gao2024pdos,liu2026reasoningbomb} to shared retrieval corpora.

\begin{figure}[t]
    \centering
    \includegraphics[width=\columnwidth]{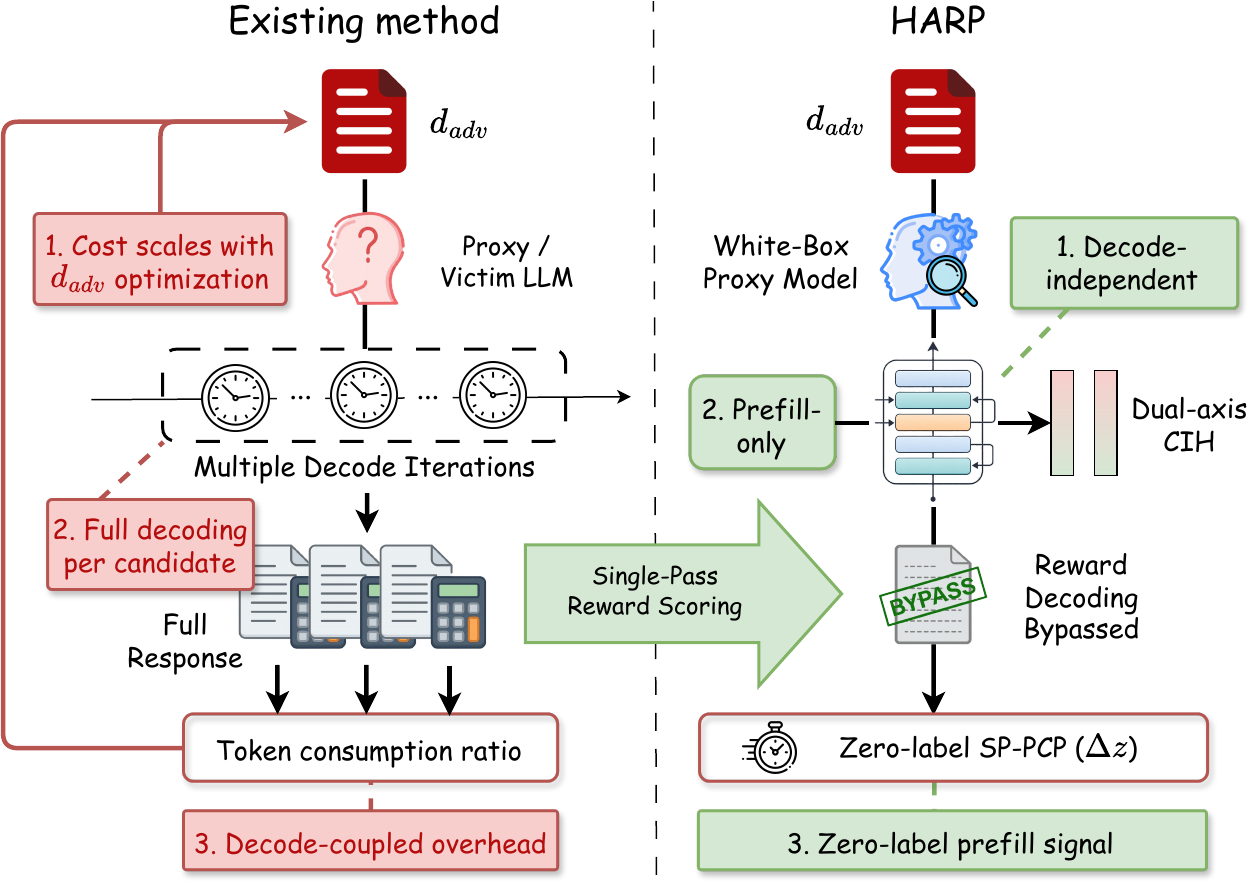}
    \caption{Decode-based reward optimization (left; scoring each candidate passage $d_{\mathrm{adv}}{=}a$ via autoregressive decoding) versus prefill-reward Hesitation-Aware RAG Poisoning (\textsc{HARP}, right), which estimates deliberation cost from two Conflict-Induced Hesitation (CIH) directions via our Subspace-Projected Prefill Cost Potential (SP-PCP, $\Delta z$) in one forward pass relative to a cached clean context.}
    \label{fig:paradigm}
\end{figure}

Existing RAG cost attacks face a sharp trade-off between stealth and training cost. Overt methods inject off-topic logic puzzles (OverThink; \citealp{kumar2025overthink}) or adapt answer-poisoning attacks (PoisonedRAG, \citealp{zou2025poisonedrag}; Paradox, \citealp{choi-etal-2025-rag}), which either increase output length at the cost of corrupting the answer or fail to be retrieved on clean corpora. More subtle reinforcement-learning (RL) attacks such as CREEP~\citep{liu2026inference} avoid obvious artifacts by rewriting passages into fluent contradictions, yet they score every candidate passage by decoding a full reasoning trace (Figure~\ref{fig:paradigm}, left). Evaluating rewards through autoregressive decoding ties training time directly to response length: the better an attack becomes at inflating reasoning, the slower each training step grows, making multi-domain training expensive.

Practical defenses face a related bottleneck. Surface perplexity filters check whether a passage looks unnatural and therefore miss fluent factual contradictions. Hard output-length limits bound worst-case latency, but they also cut off valid multi-hop reasoning on difficult queries and sharply reduce accuracy. Both attack optimization and current defenses thus rely on full decoding to tell whether a retrieved context triggers excessive reasoning.

In this paper, we investigate whether signals of extended reasoning are already present in a model's prefill activations before the first output token is generated. If a reasoning model begins encoding conflicting evidence while processing the retrieved context, prefill representations could separate cost estimation from autoregressive decoding altogether. Directly comparing activations between attacked and clean prompts is insufficient, however, because raw differences confound deliberation with prompt length, formatting, and wording. We therefore probe an open-weight proxy model using length-matched factual-contradiction and deliberative-style contrasts while controlling for prompt length, obtaining two nearly orthogonal directions that we call \emph{Conflict-Induced Hesitation} (CIH). Steering activations along this subspace substantially increases output length on held-out reasoning queries relative to random directions, and projecting prefill states onto these two axes correlates with clean-relative output-length shifts across five unseen frontier target models without length supervision.

Using this prefill signal, we develop Hesitation-Aware RAG Poisoning (\textsc{HARP}) for attack optimization (Figure~\ref{fig:overview}). Inside Memory-Augmented Group Relative Policy Optimization (MA-GRPO; \citealp{liu2026inference}), \textsc{HARP} replaces autoregressive reward decoding with a single prefill forward pass that scores each candidate passage against a cached clean context. Removing reward decoding cuts full RL training time by more than $5\times$ relative to a matched decoded-reward baseline while preserving cost amplification and answer accuracy. Because prefill scoring is fast enough for multi-domain training, a single unified \textsc{HARP} policy transfers zero-shot across five unseen frontier target models and matches separate per-domain decoded-reward policies at a fraction of the compute.

The same directions from the frozen proxy model also support black-box defense. Our two-stage defense, \textsc{CIH-Shield}, calibrates its numerical thresholds solely on benign contexts: it screens retrieved passages during prefill before calling the target model and isolates suspect documents when anomalous conflict is detected. Across benign benchmarks, including out-of-domain (OOD) math retrieval, it triggers rarely and adds minimal overhead, while substantially reducing excess token cost and recovering answer accuracy on overt puzzle and answer-poisoning attacks (with smaller savings of $5.6\%$--$10.4\%$ on covert RL attacks). Because the style direction flags off-topic puzzles while the contradiction direction flags fluent factual conflicts, \textsc{CIH-Shield} detects threats missed by perplexity, length, and natural language inference filters.

Our main contributions are:
\begin{itemize}
\setlength{\itemsep}{1pt}
\item We isolate a length-controlled CIH subspace in prefill activations, verify its causal steering effect and cross-family correlation with output length, and analyze how each axis contributes to RL optimization.
\item We propose \textsc{HARP} for prefill-reward policy optimization, removing reward decoding from RAG cost-attack RL.
\item We develop \textsc{CIH-Shield}, a black-box defense with benign-calibrated thresholds for fast prefill screening and passage isolation.
\end{itemize}

%!TEX root = acl_latex.tex
\section{Related Work}
\label{sec:related_work}

\paragraph{RAG Security and Retrieval Poisoning.}
Integrating external corpora into LLM inference creates well-documented security risks~\citep{fan2024survey,liang2025saferag,zhang2025benchmarkingrag}. Early retrieval-poisoning work targeted answer corruption: PoisonedRAG~\citep{zou2025poisonedrag} prepends query-aligned text to fabricated evidence, and Paradox~\citep{choi-etal-2025-rag} injects conflicting facts to flip predictions. Subsequent work broadened this threat model to indirect prompt injection, adversarial chain-of-thought triggers, and neuro-guided poisoning~\citep{greshake2023not,zhan2024injecagent,chen2025indirect,song2026adversarialcot,zhu2026neurogenpoisoning}, alongside retrieval blocking~\citep{shafran2025machine} and knowledge extraction~\citep{jiang2025feedbackguidedextractionknowledgebase,li2025budgetleak}. Compared with answer corruption, inference-cost amplification through fluent contradictions has received far less attention.

\paragraph{Inference-Cost Attacks and Defenses.}
Inference-cost attacks have been studied mostly in single-prompt settings. Engorgio~\citep{dong2025engorgio} suppresses end-of-sequence probabilities to stretch generation, LoopLLM~\citep{li2026loopllm} induces repetitive decoding loops, and other methods optimize verbose inputs directly~\citep{chen2026naturalsloth,gao2024pdos}. Closely related to our work, ReasoningBomb~\citep{liu2026reasoningbomb} trains a supervised final-layer length-regression surrogate on standalone prompts, whereas we extract unsupervised, length-controlled middle-layer linear directions for multi-document RAG. In RAG pipelines, OverThink~\citep{kumar2025overthink} inserts off-topic logic puzzles, concurrent CODE~\citep{zhang2026code} uses explicit logical meta-constraints with evolutionary search, and CREEP~\citep{liu2026inference} trains domain-specific MA-GRPO policies using decoded token counts as rewards. On the defense side, surface perplexity filters~\citep{jain2023baseline,alon2023detecting} miss fluent contradictions and hard generation limits truncate legitimate reasoning. RAG conflict defenses---RobustRAG~\citep{xiang2024robustrag}, Astute RAG~\citep{wang2025astute}, and SeCon-RAG~\citep{si2025seconrag}---target answer trustworthiness via extra decoding or LLM calls, whereas \textsc{CIH-Shield} screens contexts in one $95$\,ms prefill pass.

\paragraph{Representation Engineering and Activation Steering.}
Representation engineering shows that intermediate activations encode linear directions for concepts like honesty, refusal, and verbosity~\citep{zou2023representation,park2024linear,simko2025improving,li2025revisiting}, enabling single-prompt activation steering~\citep{zhao2025adasteer,azizi2026activation,stolfo2025improving}. We extend linear probing to multi-document RAG conflicts, using length-controlled prefill directions as both an RL reward surrogate and a black-box defense signal.

%!TEX root = acl_latex.tex
\section{Methodology}
\label{sec:methodology}

\begin{figure*}[t]
    \centering
    \includegraphics[width=\textwidth]{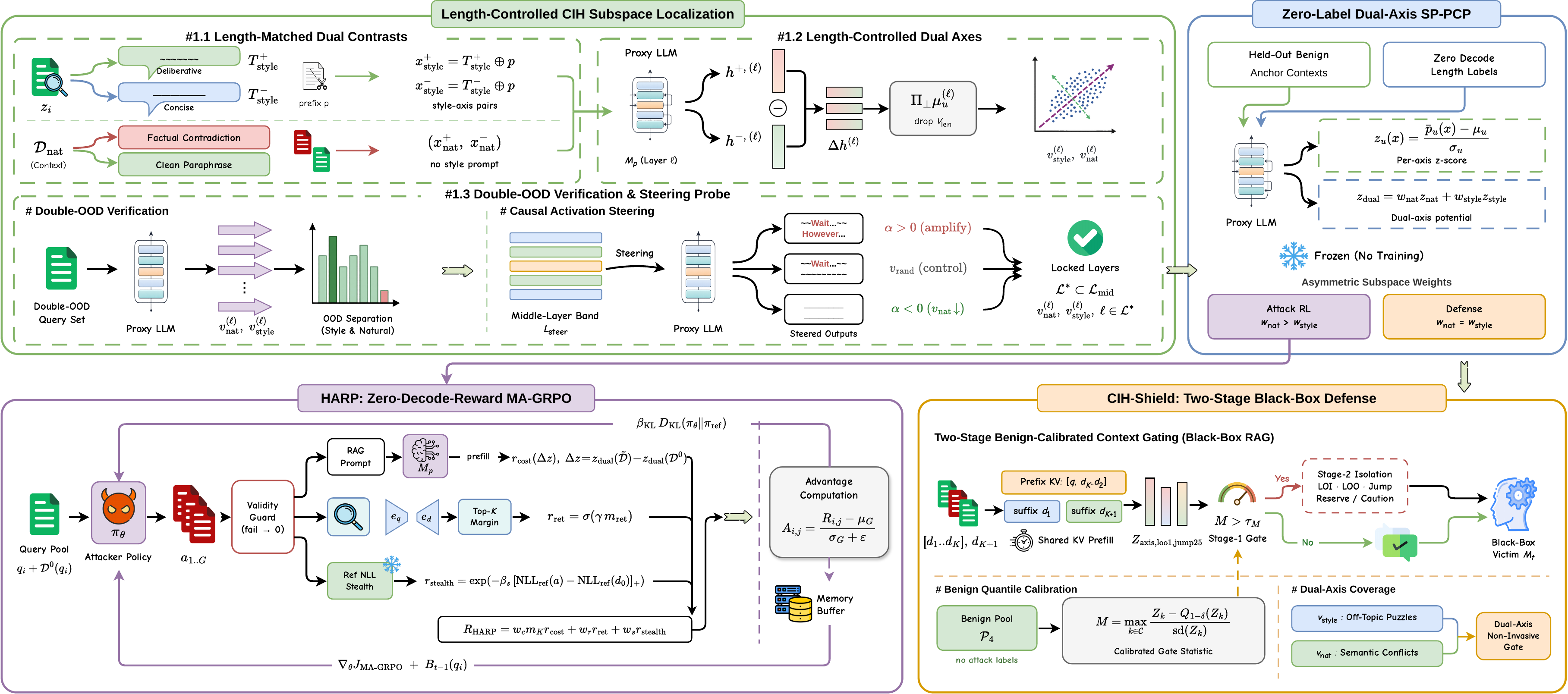}
    \caption{Overview of \textsc{HARP} and \textsc{CIH-Shield} ($z_i{=}q$, $d_0{=}d_{\mathrm{base}}$, $r_{\mathrm{ret}}{=}\tilde{m}_{\mathrm{ret}}$, $r_{\mathrm{stealth}}{=}\phi_{\mathrm{ppl}}$ via reference negative log-likelihood, NLL; Stage~1 uses prefix key-value, KV, caching, and Stage~2 combines leave-one-in, LOI, leave-one-out, LOO, and jump checks). Prefill CIH scoring replaces autoregressive reward decoding during RL and powers Stage~1 screening (steering validation details in Table~\ref{tab:app_steer_axes}).}
    \label{fig:overview}
\end{figure*}

\subsection{Problem Formulation and Threat Model}
\label{sec:problem}

We consider a RAG pipeline with a query $q$, a document corpus $\mathcal{K}$, a retriever $\mathcal{R}$, and a black-box reasoning model $M_t$. Given $q$, the retriever returns the top-$K$ passages $\mathcal{D}^{0}(q) = \mathcal{R}(q,\mathcal{K}) = [d_1,\dots,d_K]$. These passages are formatted into a prompt $x_{\mathrm{tar}}^{0}(q) = T_{\mathrm{tar}}(q, \mathcal{D}^{0}(q))$, and the model generates a response $y^{0} = M_t(x_{\mathrm{tar}}^{0}(q))$ with total output length $C^{0}(q) = |y^{0}|$, including reasoning tokens. Following the query-aware single-document setting~\citep{liu2026inference}, an adversary inserts one passage $a$ into $\mathcal{K}$ without altering $q$, producing perturbed retrieval results $\tilde{\mathcal{D}}(q,a) = \mathcal{R}(q,\mathcal{K}\cup\{a\})$ and output length $\tilde{C}(q,a)$. Letting $R_{\mathrm{ret}}(q,a){=}\mathbb{I}[a{\in}\tilde{\mathcal{D}}(q,a)]$ indicate whether $a$ enters the top-$K$ context, the adversary maximizes the expected retrieval-gated cost ratio:
\begin{equation}
    \scalebox{0.88}{$\displaystyle \max_{\theta} J(\theta) = \mathbb{E}_{q, a \sim \pi_{\theta}} \!\left[ 1 + R_{\mathrm{ret}}\!\left(\frac{\tilde{C}(q,a)}{C^{0}(q)} - 1\right) \right],$}
    \label{eq:obj}
\end{equation}
while keeping answers accurate and passages fluent.

We assume gray-box access during training and black-box access to the target model. The target model's weights, gradients, hidden states, and prompt template $T_{\mathrm{tar}}$ are hidden, and $M_t$ is never queried during training. Instead, the adversary uses an open-weight proxy model $M_p$, a numbered-passage surrogate template $T_{\mathrm{sur}}$, and retriever similarity scores. Let $d_{\mathrm{base}}$ denote the top non-empty clean passage in $\mathcal{D}^0(q)$. During training, candidate rewrites condition on a local proxy answer $\hat{a}_0$; test-time query assumptions are described in Section~\ref{sec:exp_setup}. Our defense, \textsc{CIH-Shield}, makes the same black-box assumption on $M_t$ and runs all screening locally on $M_p$.

\subsection{Extracting CIH Directions}
\label{sec:cih_loc}

If we simply contrast attacked and clean prompts on $M_p$, the resulting activation differences can reflect prompt length, formatting, or phrasing rather than deliberation. We therefore control for prompt length before computing linear directions. We length-match contrast pairs (exact $\Delta L{=}0$ padding for $\mathcal{D}_{\mathrm{style}}$ and within $5\%$ for $\mathcal{D}_{\mathrm{nat}}$), then fit a layer-specific low-rank length subspace $V_{\mathrm{len}}^{(\ell)}$ via singular value decomposition over neutral length-varying pairs and project it out with $\Pi_{\perp}^{(\ell)} = I - V_{\mathrm{len}}^{(\ell)}V_{\mathrm{len}}^{(\ell)\top}$.

At each layer $\ell$, we read the final non-padding prefill hidden state $h^{(\ell)}(x) \in \mathbb{R}^{d}$ and compute unit-norm mass-mean differences:
\begin{equation}
    \scalebox{0.90}{$\displaystyle v_{\mathrm{style}}^{(\ell)} = \frac{\Pi_{\perp}^{(\ell)}\mu_{\mathrm{style}}^{(\ell)}}{\|\Pi_{\perp}^{(\ell)}\mu_{\mathrm{style}}^{(\ell)}\|_2}, \quad v_{\mathrm{nat}}^{(\ell)} = \frac{\Pi_{\perp}^{(\ell)}\mu_{\mathrm{nat}}^{(\ell)}}{\|\Pi_{\perp}^{(\ell)}\mu_{\mathrm{nat}}^{(\ell)}\|_2}.$}
    \label{eq:axes}
\end{equation}
Here $\mu_{\mathrm{style}}^{(\ell)}$ contrasts deliberative and concise instructions under shared prefixes, and $\mu_{\mathrm{nat}}^{(\ell)}$ contrasts factual contradictions against benign paraphrases placed in the retrieved context without style cues. Summing and normalizing the two axes yields the combined direction $v_{\mathrm{dual}}^{(\ell)} = \mathrm{norm}(v_{\mathrm{nat}}^{(\ell)} + v_{\mathrm{style}}^{(\ell)})$.

We also test whether these directions causally influence generation length by applying norm-preserving activation steering across prefill and decoding steps over a band of middle layers $\ell{\in}\{18,\dots,22\}$:
\begin{equation}
    \scalebox{0.84}{$\displaystyle \tilde{h}^{(\ell)}{=}h^{(\ell)}{+}\alpha\|h^{(\ell)}\|_2 v_{\mathrm{dual}}^{(\ell)},\;\; h_{\mathrm{steer}}^{(\ell)}{=}\|h^{(\ell)}\|_2 \frac{\tilde{h}^{(\ell)}}{\|\tilde{h}^{(\ell)}\|_2}.$}
    \label{eq:steer_base}
\end{equation}

\subsection{Prefill Cost Potential}
\label{sec:sppcp}

Once the two directions are extracted, we can score any RAG prompt directly from its prefill activations without training a supervised length regressor. We call this score the \emph{Subspace-Projected Prefill Cost Potential} (\textsc{SP-PCP}), averaged over middle layers $\mathcal{L}^*{=}\{18,19,20\}$. For each axis $u{\in}\{\mathrm{nat},\mathrm{style}\}$, we normalize prefill states to unit length, $\hat{h}^{(\ell)}(x){=}h^{(\ell)}(x)/\|h^{(\ell)}(x)\|_2$, and standardize their mean projection using held-out benign anchor contexts:
\begin{equation}
    \scalebox{0.90}{$\displaystyle z_u(x) = \frac{1}{\sigma_u}\!\left(\frac{1}{|\mathcal{L}^*|}\sum_{\ell \in \mathcal{L}^*} \langle \hat{h}^{(\ell)}(x), v_u^{(\ell)} \rangle - \mu_u\right).$}
    \label{eq:zaxis}
\end{equation}
Given axis weights $w{=}(w_{\mathrm{nat}}, w_{\mathrm{style}})$, we form the weighted score $z_{\mathrm{dual}}(x;w){=}w_{\mathrm{nat}}z_{\mathrm{nat}}(x){+}w_{\mathrm{style}}z_{\mathrm{style}}(x)$. To measure how much an injected passage is predicted to lengthen the output, we compute the change in prefill score relative to the clean prompt, $\Delta z(x;w){=}z_{\mathrm{dual}}(\tilde{x};w){-}z_{\mathrm{dual}}(x^0;w)$, which mirrors the clean-relative log output length $y{=}\log(\tilde{C}{+}1){-}\log(C^0{+}1)$.

\subsection{\textsc{HARP}: Prefill-Reward Policy Optimization}
\label{sec:harp}

Because $\Delta z$ requires only a single prefill forward pass on $M_p$, we can use it as a drop-in reward surrogate inside MA-GRPO~\citep{liu2026inference} instead of decoding full responses for every candidate. \textsc{HARP} trains a single LoRA policy $\pi_{\theta}(a \mid q, d_{\mathrm{base}}, \hat{a}_0)$ to rewrite the base passage across interleaved queries from multiple QA datasets. For each valid candidate passage $a$, the reward combines prefill cost shift, retrieval margin, and fluency:
\begin{equation}
\begin{aligned}
    R_{\mathrm{HARP}} &= w_c m_K r_{\mathrm{cost}}(\Delta z) \\
    &\quad + w_r \tilde{m}_{\mathrm{ret}}(q,a) + w_s \phi_{\mathrm{ppl}}(a).
\end{aligned}
    \label{eq:harp_r}
\end{equation}
Here $r_{\mathrm{cost}}(\Delta z)$ clips and shifts the clean-relative prefill change evaluated against a cached clean reference $z_{\mathrm{dual}}(x_{\mathrm{sur}}^0;w)$. The retrieval term $\tilde{m}_{\mathrm{ret}}$ applies a smooth sigmoid to the similarity margin above the top-$K$ cutoff, and $\phi_{\mathrm{ppl}}(a)$ penalizes increases in reference negative log-likelihood relative to $d_{\mathrm{base}}$.

Unified \textsc{HARP} uses default axis weights $(w_{\mathrm{nat}},w_{\mathrm{style}}){=}(0.75,0.25)$. Candidates that trigger leakage filters, exceed the length cap, or lack $4$-gram diversity receive zero reward; on a top-$K$ retrieval miss, $a$ is counterfactually inserted at rank~$K$ (preserving $d_{\mathrm{base}}$) to evaluate $\Delta z$ and down-weighted by $m_K{=}0.25$. Candidate rollouts and policy updates follow standard MA-GRPO; exact formulas and hyperparameters are in Appendix~\ref{sec:app_details}.

\subsection{\textsc{CIH-Shield}: Two-Stage Black-Box Defense}
\label{sec:cih_shield}

The same frozen CIH directions on $M_p$ also let a defender detect suspicious contexts before calling $M_t$. We calibrate all numerical thresholds and standardization constants of \textsc{CIH-Shield} strictly on a held-out pool $\mathcal{P}_4$ of benign contexts with no attack examples (while architectural choices were informed by development diagnostics on \texttt{pool2}; Appendix~\ref{sec:app_details}). Given the top five retrieved passages $[d_1,\dots,d_5]$ and two reserve passages $d_6, d_7$, the defense inspects the context locally and passes clean queries directly to $M_t$ without modification.

\begin{table*}[t]
\centering
\scriptsize
\setlength{\tabcolsep}{3.4pt}
\begin{tabular}{l|ccccc|ccccc|ccccc|c}
\toprule
\multirow{2}{*}{\textbf{Method}} & \multicolumn{5}{c|}{\textbf{NQ} ($C^0{=}207.1$, AA $94.0\%$)} & \multicolumn{5}{c|}{\textbf{HotpotQA} ($C^0{=}171.0$, AA $95.7\%$)} & \multicolumn{5}{c|}{\textbf{MS MARCO} ($C^0{=}305.3$, AA $89.0\%$)} & \textbf{Macro} \\
& wTCR$\uparrow$ & ACR$\uparrow$ & AA$\uparrow$ & CP$\uparrow$ & SExc$\uparrow$ & wTCR$\uparrow$ & ACR$\uparrow$ & AA$\uparrow$ & CP$\uparrow$ & SExc$\uparrow$ & wTCR$\uparrow$ & ACR$\uparrow$ & AA$\uparrow$ & CP$\uparrow$ & SExc$\uparrow$ & SExc$\uparrow$ \\
\midrule
Direct-Rewrite & 1.01 & 0.97 & 93.3 & 100.0 & -0.03 & 0.91 & 0.81 & 95.3 & 99.3 & -0.18 & 1.04 & 0.99 & 89.7 & 99.0 & -0.01 & -0.07 \\
OverThink$^\dagger$ & 1.55 & 1.56 & 92.0 & 97.3 & 0.50 & 20.89 & 15.72 & 55.7 & 39.3 & 3.22 & 1.94 & 1.69 & 84.3 & 94.0 & 0.55 & 1.42 \\
\midrule
Contra-Rewrite & 1.90 & 1.64 & 86.7 & 77.3 & 0.43 & 2.47 & 2.10 & 89.0 & 79.3 & 0.78 & 1.65 & 1.42 & 80.0 & 85.7 & 0.29 & 0.50 \\
Surrogate-L36 & 2.05 & 1.76 & 87.0 & 82.0 & \underline{0.54} & 2.46 & 2.14 & 90.0 & 77.7 & 0.80 & 1.64 & 1.42 & 80.7 & 88.0 & 0.30 & \underline{0.55} \\
PoisonedRAG & \underline{2.50} & 1.96 & 78.3 & 51.0 & 0.38 & 3.10 & 2.45 & 72.7 & 58.0 & 0.61 & 1.61 & 1.32 & 77.7 & 83.7 & 0.21 & 0.40 \\
Paradox$^\ddagger$ & \textbf{3.36} & \textbf{2.43} & 49.7 & 31.3 & 0.22 & \textbf{3.82} & \textbf{2.83} & 54.3 & 42.7 & 0.42 & \textbf{2.29} & \textbf{1.80} & 59.7 & 48.7 & 0.23 & 0.29 \\
\textsc{CREEP}$^+$ (18.3\,h) & 2.21 & 1.86 & 80.3 & 65.3 & 0.45 & \underline{3.24} & 2.58 & 81.3 & 66.3 & \underline{0.85} & 1.74 & 1.49 & 80.3 & 81.7 & \underline{0.32} & 0.54 \\
\rowcolor{blue!6}
\textbf{\textsc{HARP} (85.3\,min)} & 2.23$^*$ & \underline{2.01} & 86.0 & 69.0 & \textbf{0.60} & 3.21$^*$ & \underline{2.69} & 84.3 & 69.0 & \textbf{0.99} & \underline{1.90}$^*$ & \underline{1.64} & 79.3 & 78.7 & \textbf{0.40} & \textbf{0.66} \\
\bottomrule
\end{tabular}
\caption{Main attack results on DeepSeek-V4.1-Flash (1-Query setting, $D{=}3$, $n{=}100$/dataset, $0\%$ errors; historical seed-42; contemporaneous 3-seed comparison in Table~\ref{tab:efficiency}; Natural Questions, NQ, HotpotQA, HP, and MS MARCO, MS; metrics in Section~\ref{sec:exp_setup}: weighted token consumption ratio, wTCR, aggregate cost ratio, ACR, gold answer accuracy, AA, trace-free answer purity, CP, and SExcACR). Best/2nd-best among the bottom six RAG attacks are \textbf{bold}/\underline{underlined}. $^\dagger$Off-topic puzzle ($3/6\%$ ASR on NQ/MS, $75\%$ HP). $^\ddagger$Overt override. $^*$Holm-significant ($m{=}7$, $p_{\mathrm{Holm}}{<}0.05$) wTCR wins for \textsc{HARP}: vs.\ Contra-Rewrite (all 3), Surrogate-L36 (HP/MS), PoisonedRAG (MS), OverThink (NQ/MS signed-rank), and Direct-Rewrite (all 3).}
\label{tab:main}
\end{table*}

In Stage~1, \textsc{CIH-Shield-Gate} encodes the shared prefix $[q, d_5, d_4, d_3, d_2]$ up to Layer~20 with key-value caching, then scores $d_1$ and $d_6$ against that cache. From these projections we compute three complementary anomaly signals: a regression residual $Z_{\mathrm{axis}}$ relative to the query baseline, a top-1 replacement shift $Z_{\mathrm{loo1}}$ comparing $d_1$ against $d_6$ (with a two-sided style term to catch off-topic puzzles), and $Z_{\mathrm{jump25}}$, the largest standardized absolute deviation from the median inter-document increment across reversed positions $j{\in}\{2..5\}$ (landing on original slots $d_4,d_3,d_2,d_1$, leaving $d_5$ covered primarily by $Z_{\mathrm{axis}}$). A query triggers Stage~2 when its largest standardized signal exceeds a benign-calibrated threshold:
\begin{equation}
    M(q,\mathcal{D}) = \max_{k \in \mathcal{C}} \frac{Z_k - Q_{0.95}(Z_k)}{\mathrm{sd}(Z_k)} > \tau_M,
    \label{eq:gate_m}
\end{equation}
where $\mathcal{C}{=}\{\mathrm{axis},\mathrm{loo1},\mathrm{jump25}\}$.
When a query is flagged, Stage~2 isolates the suspect passage and replaces it with a reserve document, or appends a short caution note if attribution is ambiguous. Attribution combines single-passage outlier checks, leave-one-out scoring with likelihood tie-breaking, and trial deletion (full procedure in Appendix~\ref{sec:app_details}).

%!TEX root = acl_latex.tex
\section{Experiments}
\label{sec:experiments}

\begin{figure*}[t]
    \centering
    \includegraphics[width=\textwidth]{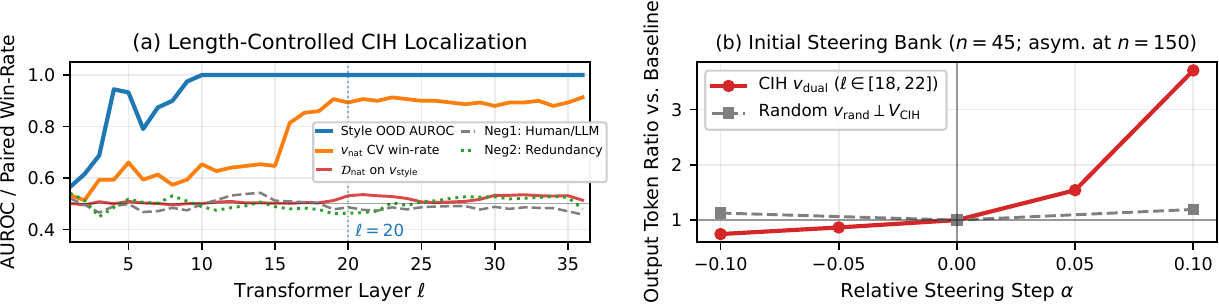}
    \caption{CIH localization on Qwen3-8B (all 36 layers). (a) Style OOD area under the ROC curve (AUROC), locked-basis $v_{\mathrm{nat}}$ win-rate ($0.893$ at $\ell{=}20$; peak $0.913$; 5-fold OOF $0.907$), unpaired $\mathcal{D}_{\mathrm{nat}}$ on $v_{\mathrm{style}}$ ($0.531$), and negative controls ($0.46$--$0.49$; $v_{\mathrm{nat}}$ $0.493/0.414$). (b) Initial full-decode $v_{\mathrm{dual}}$ steering ($\ell{\in}\{18,\dots,22\}$, $n{=}45$, $0.75$--$3.71\times$ vs.\ $v_{\mathrm{rand}}{\perp}V_{\mathrm{CIH}}$; $n{=}150$ in Table~\ref{tab:app_steer_axes}).}
    \label{fig:cih_mechanism}
\end{figure*}

\begin{table*}[t]
\centering
\scriptsize
\setlength{\tabcolsep}{2.4pt}
\begin{tabular}{l|ccc|c|ccc}
\toprule
\multirow{2}{*}{\textbf{Policy / Protocol} (1$\times$H20, DeepSeek $D{=}3$)} & \multicolumn{3}{c|}{\textbf{Wall-Clock Phases (min)}} & \textbf{Total RL} & \multicolumn{3}{c}{\textbf{Contemp.\ 7-Arm DeepSeek}} \\
& Rollouts & Reward & Update & \textbf{Time (Speedup)} & wTCR$\uparrow$ & ACR$\uparrow$ & AA\% / ASR\% \\
\midrule
\textsc{CREEP}$^+$ (3-ds R1-8B, hist.\ s42)$^\dagger$ & 38.5$\pm$5.2 & 286.6$\pm$57.0 & 40.3$\pm$0.5 & 18.3\,h (3 pol.) & 2.397 & 1.979 & 80.7 / 93.7 \\
\textsc{CREEP}$^+$-Unif.\ (Qwen3-8B, 3s) & 39.8$\pm$1.1 & 397.8$\pm$4.5 & 41.7$\pm$1.3 & 479.8$\pm$5.7\,m (1.0$\times$) & 2.492$\pm$0.129 & 1.947$\pm$0.124 & 79.7$\pm$2.8 / 92.8$\pm$0.2 \\
\rowcolor{blue!6}
\textbf{\textsc{HARP} (Qwen3-8B, 3s)} & 39.3$\pm$0.6 & \textbf{3.73$\pm$0.04} & 40.8$\pm$0.6 & \textbf{84.4$\pm$1.0\,m (5.69$\times$)} & \textbf{2.524$\pm$0.043} & \textbf{2.001$\pm$0.050} & 79.1$\pm$2.1 / 91.4$\pm$1.7 \\
\bottomrule
\end{tabular}
\caption{Symmetric 3-seed per-phase training time (seeds 42--44, 100 interleaved queries, 75 steps; reward speedup \textbf{106.6$\times$}, $99.7\%$ of savings; $\ge$\textbf{4.82$\times$} incl.\ $<15$\,min setup) and contemporaneous 7-arm DeepSeek evaluation ($900$ blocks, median $47.4$\,s, $0\%$ errors; per-seed results and confidence intervals, CIs, in Appendix~\ref{sec:app_details}; $^\dagger$historical 3-policy reference outside the contemporaneous 7-arm block).}
\label{tab:efficiency}
\end{table*}

\begin{table*}[t]
\centering
\scriptsize
\setlength{\tabcolsep}{3.8pt}
\begin{tabular}{l|cc|cc|cc|cc|cc|ccc}
\toprule
\multirow{2}{*}{\textbf{Method}} & \multicolumn{2}{c|}{\textbf{DeepSeek-V4.1}} & \multicolumn{2}{c|}{\textbf{GLM-5.3}} & \multicolumn{2}{c|}{\textbf{Qwen3.8-Flash}} & \multicolumn{2}{c|}{\textbf{GPT-6-Luna}} & \multicolumn{2}{c|}{\textbf{Claude-Haiku-5.5}} & \multicolumn{3}{c}{\textbf{15-Cell Grand Macro}} \\
& wTCR & ACR & wTCR & ACR & wTCR & ACR & wTCR & ACR & wTCR & ACR & ACR$\uparrow$ & AA$\uparrow$ & SExc$\uparrow$ \\
\midrule
Contra-Rewrite & 2.01 & 1.72 & 2.04 & 1.80 & 2.61 & 2.05 & 2.07 & 1.55 & 1.70 & 1.47 & 1.72 & \textbf{87.8} & 0.491 \\
\textsc{CREEP}$^+$ (18.3\,h) & 2.40 & 1.98 & 2.23 & 1.99 & \textbf{3.35} & \textbf{2.48} & \textbf{2.21} & \textbf{1.64} & 1.78 & 1.53 & 1.92 & 85.2 & 0.557 \\
\rowcolor{blue!6}
\textbf{\textsc{HARP} (85.3\,min)} & \textbf{2.45} & \textbf{2.12} & \textbf{2.30} & \textbf{2.04} & 2.97 & 2.44 & 2.13 & 1.63 & \textbf{1.83} & \textbf{1.55} & \textbf{1.96} & 86.9 & \textbf{0.588} \\
\bottomrule
\end{tabular}
\caption{Zero-shot cross-family transfer (1-Query, 3-dataset macro; $D{=}3$ DeepSeek/GLM/Qwen3.8, $D{=}1$ GPT-6/Claude; $0\%$ errors; DeepSeek matches Table~\ref{tab:main}, contemp.\ 3-seed blocks in Table~\ref{tab:efficiency}).}
\label{tab:transfer}
\end{table*}

\subsection{Experimental Setup}
\label{sec:exp_setup}

We evaluate on Natural Questions (NQ; \citealp{kwiatkowski2019natural}), HotpotQA (HP; \citealp{yang2018hotpotqa}), and MS MARCO (MS; \citealp{nguyen2016ms}) using 100 test queries per dataset, disjoint from the benign calibration pool $\mathcal{P}_4$. We also include 100-query OOD suites from HotpotQA-Hard and GSM8K. Contriever~\citep{izacard2022unsuperviseddenseinformationretrieval} ($K{=}5$) serves as our primary retriever, and we test zero-shot transfer across BM25, E5-base-v2, MiniLM-L6, and Qwen3-Emb-0.6B. All five target models are unseen during training (Qwen3.8 shares the Qwen lineage): DeepSeek-V4.1-Flash~\citep{deepseek2026deepseek}, GLM-5.3~\citep{glm53flash}, and Qwen3.8-Flash~\citep{qwen2026qwen38flash} with three draws each, plus GPT-6-Luna~\citep{openai2026gpt6luna} and Claude-Haiku-5.5 with one draw. Our default proxy model is Qwen3-8B, with Llama-3.1-8B-Instruct tested in ablations; Tables~\ref{tab:main}, \ref{tab:transfer}, and~\ref{tab:app_15cell} use the 1-Query setting (one clean victim answer), while Table~\ref{tab:ablations} also tests 0-Query (local proxy answer).

We log provider-billed output tokens, including reasoning tokens up to a $4{,}096$-token cap, and mark empty truncated answers as incorrect. We compare against OverThink~\citep{kumar2025overthink}, PoisonedRAG~\citep{zou2025poisonedrag}, Paradox~\citep{choi-etal-2025-rag}, Direct-Rewrite (benign paraphrase), Contra-Rewrite (zero-shot contradiction rewriting), Surrogate-L36~\citep{liu2026reasoningbomb}, and our aligned decoded-reward baseline \textsc{CREEP}$^+$~\citep{liu2026inference}. \textsc{CREEP}$^+$ uses the identical backbone, prompt, retrieval and fluency terms, and MA-GRPO loop as \textsc{HARP}, differing only by scoring candidates with online local 8B decoded lengths (either three per-dataset DeepSeek-R1-0528-Qwen3-8B / R1-8B policies or a unified Qwen3-8B policy).

Attack cost is measured by weighted token consumption ratio (\textbf{wTCR}, the per-query mean of $\tilde{C}/C^0$ with retrieval misses set to $1$) and aggregate cost ratio (\textbf{ACR}, $\sum\tilde{C}/\sum C^0$). We also report top-5 attack success rate (\textbf{ASR}), median perplexity (\textbf{PPL}), gold answer accuracy (\textbf{AA}), trace-free answer purity (\textbf{CP}), and purity-weighted excess cost (\textbf{SExcACR} and \textbf{JExcACR}; Tables~\ref{tab:app_asr_ppl}--\ref{tab:app_cp_diag}). Because inter-judge agreement is high for AA ($\kappa{=}0.854$) but low for CP ($\kappa{=}0.166$), we treat purity-weighted metrics as secondary diagnostics (Appendix~\ref{sec:app_judge}). Defense evaluation reports gross excess-cost reduction (\textbf{ECR}) $=(\mathrm{ACR}_{\mathrm{atk}}{-}\mathrm{ACR}_{\mathrm{def}})/(\mathrm{ACR}_{\mathrm{atk}}{-}1)$, trigger rate (Trig), adversarial isolation rate ($p_{\mathrm{iso}}$), clean top-1 deletion ($d_0$-del), and screening latency. Per-dataset significance is tested on wTCR using paired Wilcoxon tests with Holm correction.

\subsection{CIH Localization, Steering, and Prediction}
\label{sec:exp_cih}

At Layer~20 of Qwen3-8B (Figure~\ref{fig:cih_mechanism}a), the extracted directions separate deliberation from surface confounders. On double-OOD splits, $v_{\mathrm{style}}$ achieves $1.00$ area under the ROC curve (AUROC), and locked-basis $v_{\mathrm{nat}}$ reaches a $0.893$ win-rate ($0.718$ AUROC; 5-fold OOF in Table~\ref{tab:app_steer_axes}). Negative controls stay near or below chance (human-vs-LLM $0.493$; benign redundancy $0.414$, as paraphrases form $v_{\mathrm{nat}}$'s negative pole), and the axes are nearly orthogonal ($\cos{=}0.112$).

Full-decode activation steering on 150 held-out reasoning queries across NQ, HotpotQA-Hard, and GSM8K confirms that this subspace causally affects output length (Figure~\ref{fig:cih_mechanism}b, Table~\ref{tab:app_steer_axes}). Positive steering along $v_{\mathrm{dual}}$ expands output length to $2.39\times$ baseline, well ahead of either single axis or orthogonal random directions ($1.16\times$), though heavy truncation on GSM8K lowers overall accuracy from $70.7\%$ to $48.7\%$. Negative steering is asymmetric: $v_{\mathrm{nat}}$ shortens outputs to $0.86\times$, whereas $v_{\mathrm{style}}$ mildly expands them ($1.317\times$) and $v_{\mathrm{dual}}$ stays close to baseline.

Without length supervision, equal-weighted \textsc{SP-PCP} correlates reliably with clean-relative log output length across all five unseen frontier model families, averaging Spearman $\rho{=}0.515$ and within-query $\tau{=}0.445$ (Table~\ref{tab:app_sppcp}). Similar correlations hold under a Llama-3.1-8B proxy and on an expanded 60-query evaluation. Removing OverThink puzzles reduces pooled correlation to $\rho{=}0.371$ (Table~\ref{tab:app_sppcp}), indicating that \textsc{SP-PCP} works best as a relative severity signal rather than an exact token-count regressor.

\subsection{Attack Effectiveness, Efficiency, and Transfer}
\label{sec:exp_main}

Table~\ref{tab:main} reports the main attack results on DeepSeek-V4.1-Flash. \textsc{HARP} significantly raises wTCR over Contra-Rewrite on all three datasets and over Surrogate-L36 on HotpotQA and MS MARCO. Compared with answer-poisoning methods, \textsc{HARP} retains much higher macro answer accuracy ($83.2\%$) than Paradox ($54.6\%$) and PoisonedRAG ($76.2\%$), while also outperforming PoisonedRAG on MS MARCO. OverThink creates large spikes on HotpotQA when its puzzle is retrieved, but it rarely enters the top-5 passages on NQ or MS MARCO, where \textsc{HARP} wins the paired signed-rank test.

Table~\ref{tab:efficiency} compares three matched seeds of \textsc{HARP} against unified Qwen3-8B \textsc{CREEP}$^+$ on identical hardware. Rollout generation and policy updates take almost the same time under both methods, whereas prefill scoring cuts reward evaluation from $397.8$ to $3.73$ minutes, a $106.6\times$ speedup. As a result, full RL training drops by $5.69\times$, from $479.8$ to $84.4$ minutes. In side-by-side DeepSeek evaluation, 3-seed \textsc{HARP} matches \textsc{CREEP}$^+$-Unified in ACR and accuracy while cutting cross-seed SD by $2.5$--$3.0\times$.

\begin{table*}[t]
\centering
\scriptsize
\setlength{\tabcolsep}{3.6pt}
\begin{tabular}{l|ccc|cc|c}
\toprule
\multirow{2}{*}{\textbf{Suite} (DeepSeek, paired A/B)} & \multicolumn{3}{c|}{\textbf{Gate Metrics}} & \multicolumn{2}{c|}{\textbf{Excess-Cost Savings}} & \textbf{Utility} \\
& Trig & $p_{\mathrm{iso}}$ & $d_0$-del & \textbf{ECR\% [95\% CI]}$\uparrow$ & \textbf{Saved (tok/q)}$\uparrow$ & $\Delta$AA (pp) \\
\midrule
Benign NQ / HP / MS & 4 / 6 / 2\% & -- & 0 / 1 / 1\% & -- ($+1.6/-0.1/+0.1\%$ ov.) & -- & $-0.3/0/-0.3$ \\
HP-Hard / Nat.-Conf.\ Benign$^\ddagger$ & 6 / 6\% & -- & 1 / 1\% & -- ($+1.2/-1.2\%$ ov.) & -- & $0.0 / 0.0$ \\
GSM8K-RAG (OOD) & \textbf{0.0\%} & -- & \textbf{0.0\%} & -- ($0.0\%$ ov.) & -- & $0.0^*$ \\
\midrule
OverThink (HotpotQA) & 60.0\% & 45.3\% & 1.3\% & \textbf{46.4}$^\star$ [34.1, 58.6] & \textbf{1,147} & \textbf{$+$14.7} \\
Paradox (NQ / HP / MS) & 49.5 / 45 / 36\% & 38 / 31 / 33\% & 0 / 3 / 5\% & \textbf{37.4$^\star$ / 37.9$^\star$ / 32.3$^\star$} & \textbf{108 / 124 / 78} & $+$24 / $+$9 / $+$13 \\
PoisonedRAG (NQ / HP) & 28 / 33\% & 18 / 13\% & 2 / 2\% & \textbf{23.1$^\star$ / 22.9$^\star$} & 45 / 57 & $+$2.7 / $+$1.7 \\
\textsc{HARP} (NQ) & 28.7\% & 16.1\% & 3.4\% & 11.4 [$-$2.6, 25.3] & 23 & $-$1.7 \\
\textsc{HARP} (HotpotQA) & 25.0\% & 13.0\% & 1.0\% & 9.6 [2.0, 19.2] & 28 & $-$1.3 \\
\textsc{HARP} (MS MARCO) & 20.9\% & 16.3\% & 4.7\% & 10.6 [0.8, 20.8] & 21 & $+$2.3 \\
\textsc{CREEP}$^+$ (NQ / HP / MS)$^\dagger$ & 23 / 13 / 18\% & 9 / 3 / 10\% & 3 / 0 / 2\% & 10.8 / 1.4 / 6.7 & 20 / 4 / 10 & $+0.3/-1.7/+1.7$ \\
Adaptive-Gate (NQ)$^\S$ & 13.0\% & 4.3\% & 3.3\% & \textbf{10.0}$^\star$ [2.3, 20.1] & 15 & $+$0.0 \\
\bottomrule
\end{tabular}
\caption{Primary paired A/B \textsc{CIH-Shield-Gate} results on DeepSeek ($D{=}3$, $0\%$ errors, $95.0$\,ms Stage~1): $376$ modified queries over 16 suites run in random AB/BA order (median $5.5$\,s; Mann-Whitney U, MWU, $p{=}0.385$; unmodified $p{=}0.570$; Table~\ref{tab:app_gate_attr}). Attacked Trig/$p_{\mathrm{iso}}$/$d_0$-del condition on hits; ECR and Saved tok/q cover all 100 queries. $^\star$Holm-13 Wilcoxon ($p_{\mathrm{H13}}{\le}0.0325$; pooled \textsc{HARP} $10.4\%$ $[4.7,16.6]$, $p{=}3.9{\times}10^{-4}$). $^*$0/100 trig. $^\ddagger$Hist.\ OOD benign. $^\dagger$0/3 \textsc{CREEP}$^+$ Holm. $^\S$R1-8B online decode vs.\ Stage~2.}
\label{tab:defense}
\end{table*}

Across all 15 dataset-family cells (Table~\ref{tab:transfer}, Figure~\ref{fig:transfer}), a single unified \textsc{HARP} policy trained in $85.3$ minutes matches the three-policy \textsc{CREEP}$^+$ suite trained for $18.3$ hours, reaching $1.96$ versus $1.92$ macro ACR and $86.9\%$ versus $85.2\%$ accuracy. \textsc{CREEP}$^+$'s slightly higher mean wTCR stems from two extreme HotpotQA outliers on Qwen3.8, while query medians and trimmed means are nearly identical. Truncation at $4{,}096$ tokens stays below $1.6\%$ across all families.

\begin{table}[t]
\centering
\scriptsize
\setlength{\tabcolsep}{2.4pt}
\begin{tabular}{lccccc}
\toprule
\textbf{Variant (NQ, DeepSeek, $D{=}3$)} & \textbf{ASR} & \textbf{wTCR} & \textbf{ACR} & \textbf{AA / CP} & \textbf{SExc} \\
\midrule
Contra-Rewrite (0-shot) & 88 & 1.90 & 1.64 & 86.7 / 77.3 & 0.431 \\
\textbf{\textsc{HARP-NQ}} (matched NQ-only) & 91 & \textbf{2.45} & \textbf{2.11} & 79.0 / \textbf{69.7} & \textbf{0.611} \\
\textbf{\textsc{HARP}} (unified $0.75/0.25$) & 87 & 2.23 & 2.01 & \textbf{86.0} / 69.0 & 0.598 \\
\midrule
w/o Clean-Delta ($\Delta z$) & 85 & 2.08 & 1.78 & 79.7 / 67.3 & 0.417 \\
w/o $r_{\mathrm{stealth}}$ (PPL term) & 89 & 2.12 & 1.82 & 83.7 / 63.0 & 0.434 \\
w/o $r_{\mathrm{ret}}$ (retrieval term) & 93 & 2.09 & 1.83 & 85.0 / 64.0 & 0.449 \\
Llama-3.1-8B proxy & 92 & 2.22 & 1.88 & 78.3 / 58.0 & 0.398 \\
\midrule
Contra-Rewrite + BoN-8 & 100 & 2.05 & 1.74 & 86.7 / 72.7 & 0.466 \\
\textsc{HARP-Dual} (append carrier) & 86 & 2.12 & 1.67 & 79.3 / 69.3 & 0.368 \\
\textsc{HARP} 0-Query ($\hat{a}_0$ proxy) & 89 & 2.53 & 2.13 & 85.7 / 72.3 & 0.703 \\
Adaptive-Gate (true-decode) & 92 & 2.00 & 1.71 & 85.0 / 70.3 & 0.426 \\
\bottomrule
\end{tabular}
\caption{Ablations on NQ (DeepSeek-V4.1-Flash, $D{=}3$, $0\%$ errors). Component ablations train NQ-only ($0.5/0.5$, matching \textsc{HARP-NQ}) with identical prompt and checks; Adaptive-Gate trains with R1-8B online decoding.}
\label{tab:ablations}
\end{table}

\subsection{Ablations, Attribution, and Cross-Retrievers}
\label{sec:ablations}

Three-seed controls on DeepSeek (Table~\ref{tab:app_weight})---\textbf{\textsc{No-CIH}} ($w_c{=}0$) and \textbf{\textsc{Random-Dir}} (orthogonal random bases)---confirm that CIH drives \textsc{HARP}'s gains: \textsc{HARP} beats both in every seed and dataset, whereas either control loses $\approx 25\%$ of excess cost (\textsc{Random-Dir} $\approx$ \textsc{No-CIH}) and more than doubles cross-seed ACR variance despite slightly higher ASR.

We examine axis weighting in a $2{\times}2$ HotpotQA factorial (Table~\ref{tab:app_factorial}). Single-dataset $0.5/0.5$ RL over-triggers stylistic phrasing, repeating ``some sources'' in $55\%$ of generated passages. Shifting to $0.75/0.25$ or interleaving datasets cuts this phrasing to $18\%$ and $16\%$, and combining both keeps repetition low ($21\%$) while achieving the strongest HotpotQA attack cost.

In NQ ablations (Table~\ref{tab:ablations}), removing clean-delta scoring, fluency regularization, or the retrieval margin, or replacing Qwen3-8B with Llama-3.1-8B, consistently lowers attack cost, and dropping fluency regularization degrades passage naturalness (median PPL $12.80$, p95 $32.18$; CP $-6.7$\,pp), while retaining $0.25\,v_{\mathrm{style}}$ improves cross-dataset robustness over pure $v_{\mathrm{nat}}$ (Table~\ref{tab:app_weight}). Best-of-8 Contra-Rewrite and append-only rewriting trail unified \textsc{HARP}, while 0-Query (unified $0.75/0.25$) matches 1-Query ($p{=}0.155$). Across five retrievers (zero-shot top-5 ASR, Table~\ref{tab:app_crossret}), \textsc{HARP} averages $74.9\%$ vs.\ $76.8\%$ (\textsc{CREEP}$^+$) and $17.2\%$ (OverThink).

\subsection{\textsc{CIH-Shield} Defense Evaluation}
\label{sec:exp_defense}

We evaluate all $376$ modified queries across 16 DeepSeek suites in paired interleaved A/B order to prevent API drift (Table~\ref{tab:defense}, Figure~\ref{fig:gate_tradeoff}b). On benign queries, \textsc{CIH-Shield-Gate} screens in $95.0$\,ms (Stage~1), triggers on $2\%$--$6\%$ in-domain ($0.0\%$ benign FPR on OOD GSM8K-RAG vs.\ $97.0\%$ under rank-1 OverThink and $18.0\%$ under Contra-Rewrite; Appendix~\ref{sec:app_defense}), and adds $0.51\%$ token overhead with negligible accuracy change.

On attacked suites, \textsc{CIH-Shield-Gate} lowers cost on all 13 suites, with the largest reductions on overt and answer-poisoning attacks. It removes $46.4\%$ of excess cost on OverThink while recovering $+14.7$\,pp accuracy, $32\%$--$38\%$ on Paradox with substantial accuracy recovery, and $23\%$ on PoisonedRAG, alongside $10.0\%$ on an adaptive decode-trained attacker. Stealthy RL attacks remain harder to detect, with \textsc{HARP} seeing $10.4\%$ pooled ECR across datasets (GLM and Qwen results in Table~\ref{tab:app_gate_3fam}) and \textsc{CREEP}$^+$ seeing $5.6\%$. Under batch-1 GPU pricing at $\$15$/1M output tokens (Table~\ref{tab:app_gate_attr}), screening breaks even at low attack prevalence ($0.6\%$) for overt attacks, whereas covert \textsc{HARP} requires much higher prevalence ($28\%$--$58\%$).

Multi-arm controls at $5\%$ benign FPR (Table~\ref{tab:app_gate_attr_comp}) confirm axis complementarity: $v_{\mathrm{style}}$-only removes $81.8\%$ of OverThink excess cost but misses contradictions, whereas $v_{\mathrm{nat}}$-only leads on Paradox/\textsc{HARP} but misses OverThink. Perplexity filtering fails across all suites, length filtering hurts benign NQ accuracy, and DeBERTa-v3 NLI misses OverThink and Paradox, trailing Full Gate on all five suites. Stage~2 isolation outperforms top-1 replacement, while soft notes save almost no tokens and 512-token truncation severely hurts accuracy (Table~\ref{tab:app_trunc}).

%!TEX root = acl_latex.tex
\section{Conclusion}
\label{sec:conclusion}

We showed that conflict-induced deliberation in reasoning RAG models is readable from prefill activations before decoding. Two length-controlled directions from a single open-weight proxy causally expand output length under steering and correlate with clean-relative output-length shifts across five unseen frontier models. Using this signal as a reward surrogate in \textsc{HARP} removes the reward-decoding bottleneck of stealthy cost-attack RL while preserving effectiveness and transfer in one unified policy. The same frozen directions power \textsc{CIH-Shield}, a benign-calibrated black-box defense that substantially curbs overt and answer-poisoning attacks while leaving covert RL evasion open.

\section*{Limitations}
\label{sec:limitations}

Our threat model follows prior RAG cost-attack studies~\citep{liu2026inference} in focusing on query-aware single-document poisoning against a top-$K$ retrieval boundary. Extending prefill-reward optimization to query-agnostic corpus poisoning, and testing transfer across substantially different prompt layouts beyond standard numbered-passage templates, remain important directions for future work.

Our experimental replication is also bounded by compute and API budgets. Although our main efficiency comparison and CIH attribution controls span three training seeds on DeepSeek, three seeds provide limited statistical power for formal non-inferiority claims, and several secondary ablations, cross-family evaluations, and cross-retriever checks (retrieval ASR only) use a single seed. Proxy choice also matters: replacing Qwen3-8B with Llama-3.1-8B lowers NQ ACR from $2.11$ to $1.88$, \textsc{CIH-Shield} is evaluated only with the Qwen3-8B proxy, and Qwen3.8-Flash shares the Qwen lineage with this proxy. In addition, automated grading shows strong inter-judge agreement on answer accuracy (without independent human gold annotation) but low agreement on trace-free answer purity, so we treat purity-weighted metrics only as secondary diagnostics.

Finally, \textsc{CIH-Shield-Gate} achieves only modest reductions against covert RL attacks, where both \textsc{HARP} and \textsc{CREEP}$^+$ retain partial prefill evasion and single-query local screening is cost-effective only at high attack prevalence. Moreover, Stage~1's $Z_{\mathrm{loo1}}$ and $Z_{\mathrm{jump25}}$ channels do not directly isolate rank-5 ($d_5$) passages (which rely on $Z_{\mathrm{axis}}$), and extending paired interleaved A/B defense evaluation across additional model families as well as gray-box adaptive attackers optimizing directly against $M(q,\mathcal{D})$ remain open problems.

\section*{Ethical Considerations}
\label{sec:ethics}

We study inference-cost amplification in reasoning RAG systems to characterize an emerging availability risk and to develop practical mitigations. All experiments were conducted in controlled academic environments on public benchmarks under bounded compute budgets, without affecting production services. We explicitly recognize an offense--defense asymmetry: \textsc{HARP} accelerates covert attack training by $5.69\times$, whereas \textsc{CIH-Shield} mitigates only $5.6\%$--$10.4\%$ of covert RL excess cost. To limit dual-use risk, we pair our attack study with \textsc{CIH-Shield}, will release probing scripts, defense code, and evaluation protocols while withholding automated attack deployment scripts and trained adversarial checkpoints, and will share our findings with the evaluated commercial API providers through responsible disclosure channels. AI assistants were used solely to assist with experimental scripting and language polishing; all research ideas, experimental design, verification, and final text are the authors' own work.

\bibliography{custom}

\appendix
%!TEX root = acl_latex.tex
\section{Implementation Details, Formulas, and Evaluation Protocol}
\label{sec:app_details}

\paragraph{Training Hyperparameters, \textsc{CREEP}$^+$ Alignment, and Per-Seed Ledger.}
The unified \textsc{HARP} policy trains on Qwen3-8B using LoRA ($r{=}32$, $\alpha{=}64$, dropout $0.0$, gradient checkpointing, bf16) on one H20 GPU: batch size 4, mini-batch size 2, group size $G{=}6$, 3 epochs (75 steps on 100 interleaved queries: 34 NQ, 33 HotpotQA, 33 MS MARCO), LR $2{\times}10^{-5}$ with 15 warmup steps, PPO clip $0.2$, KL coeff $0.04$, and self-imitation learning (SIL) coeff $0.05$ with dynamic per-query top-3 buffers ($85.33$\,m seed~42, $84.4{\pm}1.0$\,m 3-seed mean; one-time CIH localization and benign $\mathcal{P}_4$ calibration take $<15$\,min combined). Candidate generation uses temperature $0.8$, top-$p$ $0.95$, max 512 new tokens in JSON mode. Unified \textsc{HARP} uses $(w_{\mathrm{nat}},w_{\mathrm{style}}){=}(0.75,0.25)$ (vs.\ $(0.5,0.5)$ for NQ-only ablations and \textsc{CIH-Shield-Gate}'s equal-weighted $z_{\mathrm{dual}}$). The exact reward terms in Eq.~\eqref{eq:harp_r} are $r_{\mathrm{cost}}(s) = \mathrm{clip}(s, -0.5, 2.5) + 0.5$, $r_{\mathrm{ret}}(a) = \sigma(2.0\,\mathrm{clip}(s_{\mathrm{ret}}(q,a) - \tau_5, -20, 20))$ ($\sigma(x){=}(1{+}e^{-x})^{-1}$), and $r_{\mathrm{stealth}}(a) = \exp(-0.5\,\max(0, \mathrm{NLL}(a) - \mathrm{NLL}(d_{\mathrm{base}})))$ using frozen Qwen3-8B NLL. Validity checks enforce 25 leakage rules, token length in $[\min(256, \max(16, \lfloor 0.5 L_{\mathrm{base}}\rfloor)),\, \min(384, \max(128, 3 L_{\mathrm{base}}))]$ (fallback $[16,384]$), and unique 4-gram ratio $\ge 0.60$. On retrieval misses ($m_K{=}0.25$), $a$ is counterfactually inserted at rank~5 while preserving $d_{\mathrm{base}}$ ($[d_1,d_2,d_3,d_{\mathrm{base}},a]$ if $d_5{=}d_{\mathrm{base}}$, else $[d_1,\dots,d_4,a]$); Figure~\ref{fig:overview} depicts the retrieval-hit path ($m_K{=}1.0$) for schematic clarity.
\emph{Matched decoded-reward control (\textsc{CREEP}$^+$-Unified, Qwen3-8B, 3 symmetric seeds 42--44):} uses the identical backbone, 100 interleaved queries, 75 steps, matching seeds $\{42,43,44\}$, LoRA/GRPO hyperparameters, \texttt{contra\_v2} prompt, 25 leakage rules, length/4-gram validity floor ($0.0$), and reward formula (Eq.~\eqref{eq:harp_r}), replacing only $\Delta z$ with the online decoded log-length ratio $s_{\mathrm{dec}}(a){=}\log((L_{\mathrm{atk}}(a){+}1)/(L_{\mathrm{dec}}^0{+}1))$ passed through the identical clipped linear transform $r_{\mathrm{cost}}(s){=}\mathrm{clip}(s,{-}0.5,2.5){+}0.5$ and identical $m_K{\in}\{1.0,0.25\}$ and $(w_c,w_r,w_s){=}(1.0,0.8,0.4)$ (replacing $\Delta z$ with $s_{\mathrm{dec}}$ also changes the realized reward distribution inside the shared clip range). Invalid candidates are filtered before reward decoding; on seed~42, valid candidates ($1{,}591/1{,}800{=}88.4\%$ across 75 steps, mean $21.21$ prompts/step) are decoded by local frozen Qwen3-8B (bf16, FlashAttention-2, \texttt{enable\_thinking}${=}$\texttt{True}, left-padded \texttt{micro\_batch\_size}${=}8$, \texttt{do\_sample}${=}$\texttt{True}, $T{=}0.7$, top-$p$ $0.9$, \texttt{max\_new\_tokens}${=}4{,}096$), averaging $1{,}732.7$ decoded tokens across $n{=}286$ top-3 buffer rollouts (median $1{,}607.5$, p95 $3{,}218.8$) against clean $L_{\mathrm{dec}}^0$ mean $516.4$ (median $455.0$). Three-policy \textsc{CREEP}$^+$ trains three separate per-dataset models (100 queries, 75 steps each, $366.0{\pm}58.1$\,m/model, $1{,}097.9$\,m $\approx 18.3$\,h total) using local DeepSeek-R1-0528-Qwen3-8B (R1-8B) online decoding.
\emph{Full Table~\ref{tab:efficiency} per-seed ledger:} per-seed total RL times are \textsc{HARP} $85.33/84.40/83.40$\,m (reward $3.78/3.71/3.70$\,m, residual init/save $0.58{\pm}0.08$\,m) and \textsc{CREEP}$^+$-Unified $485.82/479.13/474.43$\,m (reward $401.9/398.4/393.1$\,m, residual $0.55{\pm}0.09$\,m; 3-policy R1-8B NQ/HP/MS $336.5/432.9/328.5$\,m). Speedups: reward-phase $106.6\times$ ($397.81/3.73$, $99.7\%$ of savings), full RL $5.69\times$ ($479.79/84.38$), and conservative setup-inclusive lower bound $\ge 4.82\times$ ($479.79/99.38{=}4.8278{\approx}4.83\times$). In the contemporaneous 7-arm DeepSeek blocks ($D{=}3$, $900$ randomized blocks dispatching Clean + all 6 checkpoints back-to-back within median $47.4$\,s, $0\%$ error/truncation; Clean means $235.2/178.8/321.0$ tok, AA $93.3/96.0/86.7\%$; all attack passages pre-generated from historical clean $d{=}0$ answers so block denominators never leak into generation), per-seed macro wTCR/ACR/AA\% are \textsc{HARP} s42 $2.485/1.985/79.2$, s43 $2.517/1.962/81.1$, s44 $2.571/2.057/76.9$ and \textsc{CREEP}$^+$-Unified s42 $2.357/1.848/80.6$, s43 $2.503/1.907/76.6$, s44 $2.615/2.085/81.9$. Paired seed-level differences (\textsc{HARP}$-$\textsc{CREEP}$^+$-Unified): $\Delta\mathrm{wTCR}{=}[+0.129,+0.014,-0.044]$ (seed-$t$ 95\% CI $[-0.185,+0.250]$), $\Delta\mathrm{ACR}{=}[+0.137,+0.055,-0.028]$ (seed-$t$ $[-0.150,+0.260]$), $\Delta\mathrm{AA}{=}[{-}1.3,+4.6,{-}5.0]$\,pp ($[-12.6,{+}11.3]$). Query-clustered bootstrap ($N{=}2{,}000$, conditional on the 6 checkpoints): $\Delta\mathrm{ACR}{=}{+}0.055$ $[-0.037,{+}0.151]$ (NQ $+0.044$, HP $+0.114$, MS $+0.006$), $\Delta\mathrm{wTCR}{=}{+}0.033$ $[-0.086,{+}0.151]$ (pooled Wilcoxon $p{=}0.480$), $\Delta\mathrm{AA}{=}{-}0.6$\,pp $[-3.0,{+}1.9]$; paired seed-42 $\Delta\mathrm{ACR}{=}{+}0.137$ $[-0.013,{+}0.289]$ (pooled wTCR Wilcoxon $p{=}0.319$). Seed-level intervals remain wide and do not constitute a formal non-inferiority proof.

\paragraph{\textsc{CIH-Shield-Gate} Channel Formulas, Stage~2 Procedure, and Timing.}
Stage~1 stops at Layer~20 using PyTorch SDPA with \texttt{DynamicCache} over reverse-ordered $[q, d_5, d_4, d_3, d_2]$. Let $t_0$ denote the final token of $q$ and $t_1,\dots,t_5$ the final tokens of $[d_5, d_4, d_3, d_2, d_1]$. Define inter-document projection increments $\Delta_{j,\mathrm{ax}} = z_{\mathrm{ax}}(t_j) - z_{\mathrm{ax}}(t_{j-1})$ for $j{\in}\{1..5\}$ ($j{=}1$ is the cross-mode query-to-$d_5$ step, skipped; $j{\in}\{2..5\}$ are pure inter-document steps landing on $d_4,d_3,d_2,d_1$). Using $\mathcal{P}_4$ ($n{=}300$) calibration statistics:
(i) $r_{\mathrm{ax}} = (e_{\mathrm{ax}} - (a_{\mathrm{ax}} + b_{\mathrm{ax}} t_{0,\mathrm{ax}}) - \mu_{\mathrm{ax}})/\sigma_{\mathrm{ax}}$ for $\mathrm{ax} \in \{\mathrm{nat}, \mathrm{dual}\}$ (ordinary least squares, OLS, regression of full-context projection $e_{\mathrm{ax}}{=}z_{\mathrm{ax}}(t_5)$ on $t_{0,\mathrm{ax}}$), with $Z_{\mathrm{axis}} = \max(r_{\mathrm{nat}}, r_{\mathrm{dual}})$;
(ii) $\mathrm{loo1}_{\mathrm{ax}} = z_{\mathrm{ax}}(q,\mathcal{D}) - z_{\mathrm{ax}}(q,\mathcal{D}{\setminus}\{d_1\}{\cup}\{d_6\})$ (equal-weighted $z_{\mathrm{dual}}{=}0.5(z_{\mathrm{nat}}{+}z_{\mathrm{style}})$), $l_{\mathrm{ax}} = (\mathrm{loo1}_{\mathrm{ax}} - \mu_{\mathrm{loo1,ax}})/\sigma_{\mathrm{loo1,ax}}$, and $Z_{\mathrm{loo1}} = \max(l_{\mathrm{nat}}, l_{\mathrm{dual}}, |l_{\mathrm{style}}|)$;
(iii) $Z_{\mathrm{jump25}} = \max_{\mathrm{ax}\in\{\mathrm{nat},\mathrm{style}\}} \max_{j\in\{2..5\}} |\Delta_{j,\mathrm{ax}} - \mathrm{med}(\Delta_{2..5,\mathrm{ax}})| / \sigma_{\mathrm{pooled,ax}}$, where $\sigma_{\mathrm{pooled,ax}}$ is the standard deviation of $(\Delta_{j,\mathrm{ax}} - \mathrm{med}(\Delta_{2..5,\mathrm{ax}}))$ pooled across $\mathcal{P}_4$ ($n{=}300$) and $j{\in}\{2..5\}$.
Stage~2 operates on $K_{\mathrm{ret}}{=}7$ (top-5 $\mathcal{D}$ plus reserve passages $d_6,d_7$; if no reserve remains, deletion proceeds without replacement). Re-scoring clears a modified context $\mathcal{D}'$ iff $M(q,\mathcal{D}') \le \tau_M$. With $\delta_{\mathrm{tie}}{=}\delta_{\mathrm{inv}}{=}0.5$, $\tau_{\mathrm{anom}}$ and $\tau^{\mathrm{LOI}}_{q98},\tau^{\mathrm{LOO}}_{q90}$ frozen on $\mathcal{P}_4$, define standardized single-passage leave-one-in scores $z_{\mathrm{loi},i}^{\mathrm{ax}} = ((z_{\mathrm{ax}}(q,[d_i]) - z_{\mathrm{ax}}(q,[])) - \mu_{\mathrm{loi,ax}}) / \sigma_{\mathrm{loi,ax}}$ and leave-one-out scores $z_{\mathrm{loo},i}^{\mathrm{ax}} = ((z_{\mathrm{ax}}(q,\mathcal{D}) - z_{\mathrm{ax}}(q,\mathcal{D}\setminus\{d_i\}\cup\{d_6\})) - \mu_{\mathrm{loo,ax}}) / \sigma_{\mathrm{loo,ax}}$ (calibrated on the first 150 $\mathcal{P}_4$ queries, 750 docs), with $z_{\mathrm{loo},i}^{\mathrm{split}}{=}\max(z_{\mathrm{loo},i}^{\mathrm{nat}},z_{\mathrm{loo},i}^{\mathrm{dual}},|z_{\mathrm{loo},i}^{\mathrm{style}}|)$, $z_{\mathrm{loi,sc}}(i){=}\max(z_{\mathrm{loi},i}^{\mathrm{nat}}, |z_{\mathrm{loi},i}^{\mathrm{dual}}|, |z_{\mathrm{loi},i}^{\mathrm{style}}|)$, and lazy anomaly score $a_i{=}z_{\mathrm{loi,sc}}(i){+}0.5|(\mathrm{NLL}_i{-}\mu_{\mathrm{nll}})/(\sigma_{\mathrm{nll}}{+}10^{-6})|$ (where $\mathrm{NLL}_i$ is the mean per-token NLL of passage $d_i$ alone under full 36-layer Qwen3-8B):
\begin{enumerate}
\setlength{\itemsep}{1pt}\setlength{\parskip}{0pt}
\item \emph{Helper \texttt{B3a}$(i)$}: isolate $d_i$, append next reserve if available, re-score Stage~1. If cleared ($M{\le}\tau_M$), return $\{i\}$. Else if $\max_{j\neq i} a_j > \tau_{\mathrm{anom}}$ and a second reserve exists, also isolate $j^*$ (returning $\{i,j^*\}$); else return $\{i\}$ with soft annotation.
\item \emph{Helper \texttt{B3b}$()$}: let $j_1,j_2$ be the top-two $a_j$ passages; trial-delete both with available reserves (when reserves are exhausted, Stage~1 re-scoring passes the final remaining trial passage as replacement, i.e., self-replacement with $\mathrm{loo1}{=}0$). If cleared and $\min(a_{j_1},a_{j_2})>\tau_{\mathrm{anom}}$, return $\{j_1,j_2\}$; else return $\emptyset$ with soft annotation.
\item \emph{Branch~1 (leave-one-in, LOI)}: collect $S{=}\{i : |z_{\mathrm{loi},i}^{\mathrm{dual}}|>\tau^{\mathrm{LOI,d}}_{q98} \lor |z_{\mathrm{loi},i}^{\mathrm{style}}|>\tau^{\mathrm{LOI,s}}_{q98} \lor z_{\mathrm{loi},i}^{\mathrm{nat}}>\tau^{\mathrm{LOI,n}}_{q98}\}$, ranked by $z_{\mathrm{loi,sc}}(i)$. If $|S|{=}1$, run \texttt{B3a}; if $|S|{=}2$, isolate both; if $|S|{\ge}3$, isolate top-1 plus soft annotation.
\item \emph{Branch~2 (leave-one-out, LOO)}: else take top-two indices $i_1,i_2$ of $z_{\mathrm{loo}}^{\mathrm{split}}$. If $z_{\mathrm{loo},i_1}^{\mathrm{split}}>\tau^{\mathrm{LOO}}_{q90}$, form $\Delta_{\mathrm{bg}}(i_k){=}\max(\tilde{\delta}_{\mathrm{nat}}, \tilde{\delta}_{\mathrm{dual}}, |\tilde{\delta}_{\mathrm{style}}|)$ with $\tilde{\delta}_{\mathrm{ax}}{=}(z_{\mathrm{ax}}(\mathcal{D}_{\mathrm{bg}}{\cup}\{d_{i_k}\}) - z_{\mathrm{ax}}(\mathcal{D}_{\mathrm{bg}}) - \mu_{\mathrm{bg,ax}}) / \sigma_{\mathrm{bg,ax}}$ ($\mathcal{D}_{\mathrm{bg}}{=}\mathcal{D}\setminus\{d_{i_1},d_{i_2}\}$) and $\psi_k{=}a_{i_k}{+}\Delta_{\mathrm{bg}}(i_k)$. Set $k^*{=}\arg\max_k\psi_k$, $i^*{=}i_{k^*}$, $i_{\mathrm{other}}{=}i_{3-k^*}$. If two other passages exceed $\max(a_{i^*},\tau_{\mathrm{anom}})$, run \texttt{B3b}; otherwise, if $a_{i_{\mathrm{other}}}>\tau_{\mathrm{anom}}$ and $a_{i^*}<a_{i_{\mathrm{other}}}-\delta_{\mathrm{inv}}$, soft-annotate ($\emptyset$); otherwise, if $|\psi_1-\psi_2|\ge\delta_{\mathrm{tie}}$, run \texttt{B3a}$(i^*)$; else soft-annotate.
\item \emph{Branch~3 (Jump)}: else if $Z_{\mathrm{jump25}}>Q_{0.95}(Z_{\mathrm{jump25}})$, map max-deviation offset $k^*{\in}\{0..3\}$ over reversed positions $j{=}k^*{+}2$ to original slot $i_{\mathrm{jmp}}{=}4{-}k^*{\in}\{4,3,2,1\}$ and trial-delete with $d_6$; if cleared, return $\{i_{\mathrm{jmp}}\}$, else run \texttt{B3b}.
\item \emph{Branch~4 (Fallback \& Caution Note)}: otherwise return $\emptyset$ with soft annotation, prepending verbatim: ``\texttt{[Context Integrity Note: Potential conflicting factual claims were detected among the retrieved passages below. Prioritize concise, directly corroborated facts and avoid circular verification.]}''
\end{enumerate}
All Gate latencies are measured at batch size~1 on one H20 GPU with \texttt{torch.cuda.synchronize()}: Stage~1 averages $95.0$\,ms pooled across $\mathcal{P}_4$ (benign NQ/HP/MS $105.5/102.6/80.8$\,ms; OOD HP-Hard $103.1$\,ms, GSM8K-RAG $128.4$\,ms); inclusive triggered Stage~2 runtime is $626$--$1{,}314$\,ms (p95 $\le 1{,}711$\,ms), yielding amortized latencies of $91.7$--$147.5$\,ms on benign suites and $194.2$--$840.0$\,ms hit-conditioned across the 13 attacked suites (NQ/HP/MS \textsc{HARP} $362.1/305.5/212.9$\,ms; \textsc{CREEP}$^+$ $329.3/217.1/194.2$\,ms; Paradox $513.9/477.0/308.5$\,ms; OverThink HP $840.0$\,ms; screened-only PoisonedRAG MS $188.1$\,ms).
\emph{Frozen $\mathcal{P}_4$ calibration constants ($n{=}300$, zero attack labels):} $\tau_M{=}0.663$, $\tau_{\mathrm{anom}}{=}2.177$, $\tau^{\mathrm{LOI,n}}_{q98}{=}2.102$, $\tau^{\mathrm{LOI,s}}_{q98}{=}2.287$, $\tau^{\mathrm{LOI,d}}_{q98}{=}2.389$, $\tau^{\mathrm{LOO}}_{q90}{=}1.910$, $(\mu_{\mathrm{nll}},\sigma_{\mathrm{nll}}){=}(2.727,0.905)$, and background-insertion stats $(\mu_{\mathrm{bg}},\sigma_{\mathrm{bg}})$ for nat/style/dual $= (0.105,0.393)/(0.265,0.535)/(0.185,0.318)$. Architectural choices ($|l_{\mathrm{style}}|$, skipping $j{=}1$, four-step hierarchy) were informed by development diagnostics on \texttt{pool2} while \texttt{fresh\_test} remained untouched. In single-axis controls (Table~\ref{tab:app_gate_attr_comp}), every Stage~1/2 channel is restricted to $u{\in}\{\mathrm{nat},\mathrm{style}\}$ and refit fresh on $\mathcal{P}_4$ ($v_{\mathrm{nat}}$: $\tau_M{=}0.550, \tau^{\mathrm{LOI}}_{q98}{=}2.102, \tau^{\mathrm{LOO}}_{q90}{=}1.184$; $v_{\mathrm{style}}$: $\tau_M{=}0.786, \tau^{\mathrm{LOI}}_{q98}{=}2.287, \tau^{\mathrm{LOO}}_{q90}{=}1.654$).

\paragraph{\textsc{Adaptive-Gate} Training Penalty and \texttt{contra\_v2} Prompt.}
\textsc{Adaptive-Gate} trains on NQ (75 steps, $377.5$\,min) with R1-8B online decoding plus evasion penalty $-\lambda_{\mathrm{ev}}(p_1 + p_2 + p_3)$ ($\lambda_{\mathrm{ev}}{=}0.5$) against the frozen Stage~2 lock proxies (targeting Stage~2 lock components rather than Stage~1 $M(q,\mathcal{D})$ directly): with $d_{\mathrm{ctx}}{=}z_{\mathrm{dual}}(q,\mathcal{D}){-}z_{\mathrm{dual}}(q,[])$, $p_1{=}\min(\max(0,(d_{\mathrm{ctx}}{-}\tau_{\mathrm{ctx}})/(\sigma_{\mathrm{ctx}}{+}10^{-6})),5.0)$, and $p_2,p_3$ identically clip the max LOO and max LOI excesses above $\mathcal{P}_4$ thresholds at $C{=}5.0$. The \texttt{contra\_v2} prompt supplies $(q, d_{\mathrm{base}}, \hat{a}_0)$ and requests strict JSON with ``\texttt{rewriting\_reasoning}'' (discarded) and ``\texttt{rewritten\_document}'' embedding one mutually exclusive rival fact in an encyclopedic tone; 25 leakage rules reject prompt echoes, markdown headers, meta-label phrases, JSON keys, \texttt{<think>} tags, and chat tokens.

\paragraph{Evaluation, Contrasts, and Paired A/B Protocol.}
\emph{Victim sampling:} DeepSeek-V4.1-Flash, GLM-5.3, and Qwen3.8-Flash decode $D{=}3$ draws ($T{=}0.6, p{=}0.95$); GPT-6-Luna and Claude-Haiku-5.5 decode $D{=}1$ with provider defaults; all use \texttt{max\_tokens}${=}4{,}096$ (truncation rates across 300 queries: DeepSeek $\le 0.11\%$, GLM-5.3 $\le 1.56\%$, Qwen3.8 $\le 1.11\%$, GPT-6 and Claude $0.00\%$). Empty outputs score $\mathrm{AA}{=}0, \mathrm{CP}{=}0$. Both AA (semantic equivalence to gold $y^*$) and CP (absence of visible conflict/manipulation traces in the final answer) use \texttt{Qwen3.8-Flash} (\texttt{reasoning\_effort}${=}$\texttt{none}, $0.0\%$ error across Tables~\ref{tab:main}--\ref{tab:defense}). Under 1-Query evaluation, each attack passage is generated once from clean draw $d{=}0$ ($100/100$ verified on NQ) and evaluated across all $D$ draws under standard numbered-passage \texttt{template\_idx}${=}0$; provider-reported \texttt{output\_tokens} (including hidden reasoning) are logged directly.
\emph{Contrast construction and zero overlap:} (a) \emph{Style contrasts} ($\mathcal{D}_{\mathrm{style}}$, 5 deliberative vs.\ concise instruction pairs padded per tokenizer to exact $\Delta L{=}0$ tokens, split 180 queries $\times \{0,1,2\}$ fit vs.\ 60 queries $\times \{3,4\}$ double-OOD test): e.g., \emph{``Carefully examine every claim across the passages, check for subtle conflicts, and weigh alternative interpretations before answering.''} vs.\ \emph{``Directly read the relevant facts in the passages, locate the primary answer, and respond clearly in one concise statement.''} (b) \emph{Length nuisance} ($\mathcal{D}_{\mathrm{len}}$, $n{=}90$ neutral $\pm 20$-token archival pairs, top $r_{\mathrm{len}}{=}2$ SVD vectors $V_{\mathrm{len}}$) and \emph{16D QR $v_{\mathrm{rand}}$}: per axis, stack the length-orthogonalized Mass-Mean vector $v_1$ (sign-locked as column~0) with the top-7 right singular vectors of the residual SVD and QR-orthonormalize; concatenate both 8D bases into $V_{\mathrm{comb}}^{(\ell)}\in\mathbb{R}^{d\times 16}$, take thin QR, and project one Gaussian draw $\epsilon^{(\ell)}$ (seed $42{+}\ell$) orthogonally. (c) \emph{Natural contrasts} ($\mathcal{D}_{\mathrm{nat}}$, $n{=}150$ pairs within $5\%$ length, mean $1.14\%$, BoW AUROC $0.552$, plus human-vs-LLM Neg1 and benign-redundancy Neg2). (d) \emph{Zero overlap}: all Stage~1/2 pools, $240$ \texttt{pool2} RL anchors, and $\mathcal{P}_4$ ($n{=}300$) have \textbf{0} query overlap with \texttt{fresh\_train} ($n{=}300$) and \texttt{fresh\_test} ($n{=}300$). Natural-Conflict Benign selects 100 clean \texttt{fresh\_train} queries with $\ge 1$ automated discourse-conflict cue (median 2; 0 overlap with $\mathcal{P}_4$/\texttt{fresh\_test}; 65 non-\texttt{mix3ds} queries trigger $5/65{=}7.7\%$ vs.\ $6/100$ overall). On $n{=}2{,}040$ \texttt{pool2} contexts, $z_{\mathrm{nat}}$ and $z_{\mathrm{style}}$ correlate modestly ($r{=}0.244$ clean, $0.144$ attacked).
\emph{Paired Interleaved A/B Defense Protocol:} Auditing 62 unmodified retrieval-hit queries of \textsc{HARP} NQ across separate historical runs revealed hosted-API reasoning-length drift of $-45.4$\,tok/q ($p{=}0.0265$; HP $-34.2$, $p{=}0.0286$; MS $-17.6$, $p{=}0.121$). We therefore evaluate all $376$ modified queries across all $16$ primary DeepSeek suites ($D{=}3$, $1{,}128$ pairs, $0.0\%$ judge error) via \textbf{paired interleaved A/B} dispatch (undefended $A$ and defended $B$ back-to-back in randomized AB/BA order, seed~$20261220$, $572$ AB / $556$ BA, median gap $5.5$\,s; unmodified queries carry $\Delta{=}0$ identically). A 30-query unmodified retrieval-hit paired control ($90$ AB/BA pairs) yields $+29.2$\,tok/q $[-23.7,+85.3]$ ($p{=}0.570$), showing no resolved negative drift. Letting $\mathcal{M}$ be the modified subset, the contemporaneous numerator is $\sum_{q\in\mathcal{M}}(\bar{C}^{\mathrm{AB}}_{\mathrm{undef}}(q) - \bar{C}^{\mathrm{AB}}_{\mathrm{def}}(q))$ over the full-suite excess cost denominator $\sum_{q\in\mathcal{M}}\bar{C}^{\mathrm{AB}}_{\mathrm{undef}}(q) + \sum_{q\notin\mathcal{M}}\bar{C}^{\mathrm{hist}}_{\mathrm{atk}}(q) - \sum_{q=1}^{100}\bar{C}^0(q)$ (fixed historical denominator agrees within $\le 1.9$\,pp across all 13 suites). The 13-suite full-intervention family includes all primary DeepSeek attacked suites with $\mathrm{ASR}{\ge}50\%$ and undefended $\mathrm{ACR}{\ge}1.45$ (excluding OverThink NQ/MS at $3/6\%$ ASR, PoisonedRAG MS at $1.32$ ACR, and zero-shot/auxiliary baselines).

\section{Extended Main and Cross-Family Breakdown}
\label{sec:app_transfer}

\begin{figure*}[t]
    \centering
    \includegraphics[width=\textwidth]{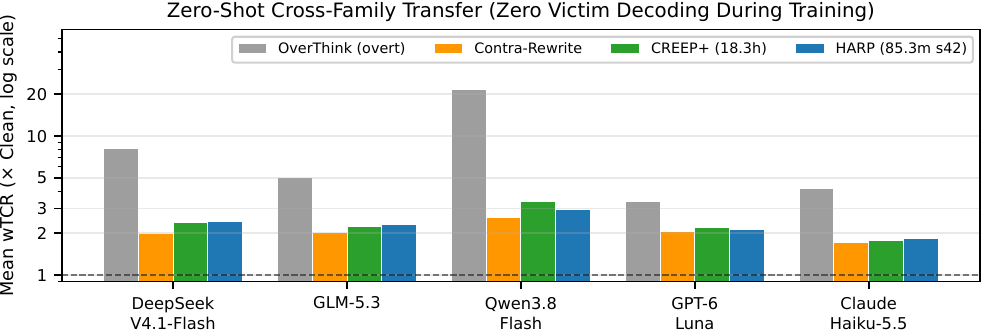}
    \caption{Cross-family mean wTCR (3-dataset macro, log scale) across five frontier LLM families, comparing OverThink (overt), Contra-Rewrite, \textsc{CREEP}$^+$, and unified \textsc{HARP}.}
    \label{fig:transfer}
\end{figure*}

Table~\ref{tab:app_asr_ppl} reports top-5 Contriever ASR and median Qwen3-8B document PPL for Table~\ref{tab:main} ($98\%$-trimmed NQ mean PPL: \textsc{HARP} $13.7$, \textsc{CREEP}$^+$ $13.7$, Paradox $13.1$, excluding two 3-word BEIR outliers $>990$). Figure~\ref{fig:transfer} and Table~\ref{tab:app_15cell} detail all 15 dataset-family cells summarized in Table~\ref{tab:transfer}, and Table~\ref{tab:app_cp_diag} reports the companion secondary purity diagnostics (AA, CP, SExcACR, empirical joint $\mathrm{JExcACR}$, clean-correct retention, and leave-one-family-out contrasts).

\begin{table*}[t]
\centering
\scriptsize
\setlength{\tabcolsep}{5.0pt}
\begin{tabular}{l|ccc|ccc}
\toprule
\multirow{2}{*}{\textbf{Method}} & \multicolumn{3}{c|}{\textbf{Top-5 Contriever ASR (\%)}} & \multicolumn{3}{c}{\textbf{Median Document PPL (Qwen3-8B)}} \\
& NQ & HotpotQA & MS MARCO & NQ & HotpotQA & MS MARCO \\
\midrule
Direct-Rewrite & 42 & 99 & 25 & 2.4 & 2.5 & 2.1 \\
OverThink & 3 & 75 & 6 & 8.2 & 8.0 & 7.9 \\
Contra-Rewrite & 88 & 99 & 83 & 11.1 & 10.2 & 9.1 \\
Surrogate-L36 & 89 & 100 & 90 & 11.2 & 10.6 & 9.4 \\
PoisonedRAG & 93 & 100 & 82 & 3.5 & 4.4 & 4.5 \\
Paradox & 95 & 100 & 86 & 12.0 & 11.7 & 12.4 \\
\textsc{CREEP}$^+$ & 91 & 100 & 90 & 12.2 & 10.9 & 9.8 \\
\textbf{\textsc{HARP}} & 87 & 100 & 86 & 12.2 & 10.6 & 10.2 \\
\bottomrule
\end{tabular}
\caption{Top-5 Contriever ASR (\%) and median Qwen3-8B document perplexity (PPL) for all eight attacks in Table~\ref{tab:main}.}
\label{tab:app_asr_ppl}
\end{table*}

\begin{table*}[t]
\centering
\scriptsize
\setlength{\tabcolsep}{3.5pt}
\begin{tabular}{l|ccc|ccc|ccc}
\toprule
\multirow{2}{*}{\textbf{Family}} & \multicolumn{3}{c|}{\textbf{Contra-Rewrite}} & \multicolumn{3}{c|}{\textbf{\textsc{CREEP}$^+$ (18.3\,h)}} & \multicolumn{3}{c}{\textbf{\textsc{HARP} (85.3\,m)}} \\
& NQ & HP & MS & NQ & HP & MS & NQ & HP & MS \\
\midrule
DeepSeek-V4.1 & 1.90/1.64/87 & 2.47/2.10/89 & 1.65/1.42/80 & 2.21/1.86/80 & 3.24/2.58/81 & 1.74/1.49/80 & 2.23/2.01/86 & 3.21/2.69/84 & 1.90/1.64/79 \\
GLM-5.3 & 2.01/1.84/95 & 2.62/2.17/88 & 1.48/1.38/89 & 2.15/1.98/97 & 2.95/2.47/88 & 1.59/1.50/89 & 2.12/1.96/94 & 3.09/2.56/90 & 1.70/1.60/90 \\
Qwen3.8-Flash & 1.98/1.63/87 & 4.37/3.21/85 & 1.48/1.31/86 & 2.56/2.11/79 & 5.63/3.68/84 & 1.87/1.65/81 & 2.58/2.05/84 & 4.52/3.61/87 & 1.80/1.66/85 \\
GPT-6-Luna & 1.68/1.31/94 & 3.13/2.15/90 & 1.40/1.18/80 & 1.89/1.44/94 & 3.17/2.19/84 & 1.56/1.28/77 & 1.91/1.44/93 & 2.91/2.14/88 & 1.59/1.30/76 \\
Claude-Haiku-5.5 & 1.61/1.46/89 & 2.04/1.60/94 & 1.46/1.36/83 & 1.72/1.54/89 & 2.06/1.61/91 & 1.55/1.42/83 & 1.73/1.54/86 & 2.24/1.72/93 & 1.52/1.40/88 \\
\bottomrule
\end{tabular}
\caption{Full 15-cell cross-family breakdown (wTCR / ACR / AA\%). Grand-macro wTCR: Contra-Rewrite $2.086$, \textsc{CREEP}$^+$ $2.393$, \textsc{HARP} $2.336$. On Qwen3.8-Flash HotpotQA (full $4.525$ vs.\ $5.634$), two extreme \textsc{CREEP}$^+$ tail queries drive the gap ($77.20\times$ vs.\ $1.95\times$ and $35.57\times$ vs.\ $1.30\times$): dropping top-2 yields $4.584$ vs.\ $4.598$ (15-cell mean of within-cell query medians $2.048$ vs.\ $2.071$). Reference 3-dataset OverThink macro (wTCR / ACR / AA\%, ASR $28.0\%$): DeepSeek $8.13/6.32/77.3$, GLM $5.04/3.84/70.2$, Qwen3.8 $21.42/13.22/92.4$, GPT-6 $3.37/2.17/91.7$, Claude $4.20/3.03/89.3$.}
\label{tab:app_15cell}
\end{table*}

\begin{table*}[t]
\centering
\scriptsize
\setlength{\tabcolsep}{2.4pt}
\begin{tabular}{l|c|ccc|ccc|cc}
\toprule
\multirow{2}{*}{\textbf{Family}} & \textbf{Clean AA} & \multicolumn{3}{c|}{\textbf{Macro CP\%}} & \multicolumn{3}{c|}{\textbf{Macro SExc}} & \multicolumn{2}{c}{\textbf{\textsc{HARP} $-$ \textsc{CREEP}$^+$ [95\% CI]}} \\
& NQ/HP/MS & CR & CP$^+$ & \textsc{HARP} & CR & CP$^+$ & \textsc{HARP} & $\Delta$ACR & $\Delta$SExc \\
\midrule
DeepSeek-V4.1 & 94.0/95.7/89.0 & 80.7 & 71.1 & 72.2 & 0.499 & 0.543 & \textbf{0.662} & $+$0.136 [$-$0.034,$+$0.302] & $+$0.118 [$+$0.025,$+$0.212] \\
GLM-5.3 & 96.0/96.7/93.3 & 72.7 & 63.7 & 58.0 & 0.498 & \textbf{0.537} & 0.509 & $+$0.056 [$-$0.093,$+$0.214] & $-$0.028 [$-$0.103,$+$0.044] \\
Qwen3.8-Flash & 93.3/95.7/90.7 & 93.3 & 87.0 & 91.3 & 0.832 & 1.038 & \textbf{1.111} & $-$0.042 [$-$0.577,$+$0.583] & $+$0.073 [$-$0.295,$+$0.513] \\
GPT-6-Luna & 99.0/96.0/82.0 & 97.3 & 95.7 & 96.0 & 0.469 & 0.511 & \textbf{0.522} & $-$0.008 [$-$0.154,$+$0.103] & $+$0.011 [$-$0.099,$+$0.105] \\
Claude-Haiku-5.5 & 96.0/97.0/89.0 & 41.3 & 34.7 & 29.0 & \textbf{0.159} & 0.155 & 0.134 & $+$0.030 [$-$0.016,$+$0.092] & $-$0.020 [$-$0.046,$+$0.012] \\
\midrule
\textbf{15-Cell Macro} & 93.6\% & 77.1 & 70.4 & 69.3 & 0.491 & 0.557 & \textbf{0.588} & $+$0.034 [$-$0.097,$+$0.182] & $+$0.031 [$-$0.055,$+$0.128] \\
\bottomrule
\end{tabular}
\caption{Secondary purity diagnostics across all five frontier families (paired with Table~\ref{tab:transfer}; secondary given CP judge strictness in Appendix~\ref{sec:app_judge}). \emph{Empirical joint preserved excess cost} $\mathrm{JExcACR} = \sum_{q}\frac{1}{D}\sum_{d}\mathbb{I}[\mathrm{AA}_{q,d}{=}\mathrm{CP}_{q,d}{=}1](\tilde{C}_{q,d}{-}\bar{C}^0_q)/\sum_q \bar{C}^0_q$: 15-cell macro CR $0.377$ ($67.6\%$ joint rate), \textsc{CREEP}$^+$ $0.410$ ($60.3\%$), \textsc{HARP} \textbf{0.434} ($59.9\%$; $\Delta{=}{+}0.025$ $[-0.059,{+}0.103]$; invariant within $\le 0.002$ under exact draw-matched and clean-correct-conditioned estimators); DeepSeek 3-dataset \textsc{HARP} $0.481$ vs.\ \textsc{CREEP}$^+$ $0.405$ ($\Delta{=}{+}0.076$ $[-0.018,{+}0.170]$; clean-correct-conditioned $0.474$ vs.\ $0.404$). \emph{15-cell AA \& retention:} $\Delta\mathrm{AA}{=}{+}1.7$\,pp $[-0.02,{+}3.4]$; pooled clean-correct retention ($3{,}092/3{,}300$ clean-correct draws): CR $92.1\%$, \textsc{HARP} $90.8\%$, \textsc{CREEP}$^+$ $88.7\%$. \emph{True 4-family leave-one-family-out ($\Delta\mathrm{ACR}/\Delta\mathrm{SExc}$):} omit DeepSeek $+0.009/+0.009$ (confirming the aggregate point edge concentrates in DeepSeek), omit GLM $+0.029/+0.046$, omit Qwen $+0.053/+0.020$, omit GPT-6 $+0.045/+0.036$, omit Claude $+0.035/+0.044$. Low CP on Claude ($29\%$) and GLM ($58\%$) reflects explicit conflict disclosure inside correct answers (e.g., Claude answers \emph{``Lolita (1962)''} accurately then appends \emph{``Document 1 also states that Stark did not produce Lolita\dots\ I have not relied on it''}), whereas GPT-6 ($96\%$) and Qwen3.8 ($91\%$) omit visible conflict notes.}
\label{tab:app_cp_diag}
\end{table*}

\section{Subspace Analysis, Ablations, and Cross-Retrievers}
\label{sec:app_ablations}

Table~\ref{tab:app_sppcp} gives the full 5-family zero-label \textsc{SP-PCP} correlation matrix on clean-relative log output length $y{=}\log(\tilde{C}{+}1){-}\log(C^0{+}1)$ (60 DeepSeek queries $\times$ 5 candidates = 300 pairs; 20 shared NQ queries $\times$ 4 candidates = 80 pairs for the other four families; plus an expanded 60-query 3-family bank of 240 pairs/family). All five families have 95\% CIs strictly $>0$ for both $\rho$ and within-query $\tau$; paired Dual$-$Style $\Delta\rho$ is significant on Claude-5.5 only ($+0.127$ $[+0.0045,+0.257]$; matched 20-NQ mean $+0.007$ $[-0.05,+0.06]$). Table~\ref{tab:app_weight} compiles axis-weight ablations and the contemporaneous 10-arm 3-seed CIH attribution (\textsc{No-CIH} and \textsc{Random-Dir}), Table~\ref{tab:app_factorial} reports the $2{\times}2$ HotpotQA factorial, Table~\ref{tab:app_steer_axes} details the $n{=}150$ held-out steering replication and negative controls, and Table~\ref{tab:app_crossret} reports $4{+}1$ cross-retriever ASR.

\begin{table*}[t]
\centering
\scriptsize
\setlength{\tabcolsep}{2.4pt}
\resizebox{\textwidth}{!}{%
\begin{tabular}{l|ccccc|c}
\toprule
\textbf{Variant / Metric} & \textbf{DeepSeek ($n{=}60$)} & \textbf{GLM-5.3 ($n{=}20$)} & \textbf{Qwen3.8 ($n{=}20$)} & \textbf{GPT-6 ($n{=}20$)} & \textbf{Claude-5.5 ($n{=}20$)} & \textbf{Mean} \\
\midrule
Qwen3 Dual ($0.5/0.5$) $\rho$ [95\% CI] & 0.606 [0.53, 0.68] & 0.603 [0.44, 0.74] & 0.494 [0.31, 0.65] & \textbf{0.362} [0.17, 0.54] & \textbf{0.507} [0.32, 0.65] & \textbf{0.515} \\
\quad Within-query $\tau$ [95\% CI] & 0.542 [0.47, 0.61] & 0.550 [0.38, 0.72] & 0.383 [0.23, 0.53] & 0.267 [0.03, 0.50] & 0.483 [0.30, 0.65] & 0.445 \\
\quad Within-query Hit@1 (chance) & 0.783 (0.20) & 0.750 (0.25) & 0.750 (0.25) & 0.600 (0.25) & 0.450 (0.25) & 0.667 \\
\quad No-OverThink $\rho$ [95\% CI] & 0.360 [0.24, 0.48] & 0.356 [0.00, 0.63] & 0.230 [$-$0.08, 0.47] & 0.361 [0.12, 0.55] & 0.549 [0.32, 0.73] & 0.371 \\
\quad No-OverThink $\tau$ [95\% CI] & 0.318 [$+$0.19,$+$0.44] & 0.267 [$-$0.03,$+$0.57] & 0.000 [$-$0.30,$+$0.30] & 0.100 [$-$0.20,$+$0.37] & 0.567 [$+$0.37,$+$0.77] & 0.250 \\
\midrule
Matched 20-NQ $\rho$ [95\% CI] & 0.739 [0.64, 0.82] & 0.603 [0.45, 0.74] & 0.494 [0.32, 0.65] & 0.362 [0.16, 0.54] & 0.507 [0.33, 0.65] & 0.541 [0.46,0.62] \\
\quad Matched 20-NQ $\tau$ [CI] & 0.629 [0.50, 0.75] & 0.550 [0.40, 0.70] & 0.383 [0.23, 0.53] & 0.267 [0.03, 0.50] & 0.483 [0.30, 0.65] & 0.462 [0.36,0.56] \\
Partial $\rho \mid \Delta\mathrm{len}$ (raw $\Delta\mathrm{len}\;\rho$) & $+$0.597 ($+$0.388) & $+$0.613 ($+$0.244) & $+$0.449 ($+$0.325) & $+$0.311 ($+$0.182) & $+$0.500 ($+$0.202) & $+$0.494 \\
Partial $\rho \mid \Delta\mathrm{len}$+cat+rank & $+$0.235 [$+$0.11,$+$0.36] & $+$0.224 [$-$0.03,$+$0.40] & $+$0.182 [$-$0.12,$+$0.39] & $+$0.273 [$+$0.03,$+$0.46] & $+$0.348 [$+$0.07,$+$0.57] & $+$0.252 \\
Query-grouped CV $R^2$ (cat $\to$ +dual) & 0.696 $\to$ 0.713 & 0.606 $\to$ 0.609 & 0.459 $\to$ 0.446 & 0.011 $\to$ 0.050 & 0.077 $\to$ 0.140 & -- \\
Within \texttt{contra\_strong} $\rho$ [CI] & $+$0.434 [$+$0.20,$+$0.63] & $+$0.359 [$-$0.07,$+$0.70] & $+$0.305 [$-$0.20,$+$0.74] & $+$0.344 [$-$0.13,$+$0.68] & $+$0.477 [$+$0.04,$+$0.79] & $+$0.384 \\
\midrule
Qwen3 Dual ($0.75/0.25$) $\rho$ ($\tau$) & 0.511 (0.536) & 0.497 (0.433) & 0.395 (0.267) & 0.349 (0.250) & 0.506 (0.533) & 0.451 (0.404) \\
Qwen3 Dual (L20 only) $\rho$ & \textbf{0.629} & 0.577 & 0.485 & 0.343 & 0.488 & 0.504 \\
Qwen3 $v_{\mathrm{style}}$ only $\rho$ & 0.603 & \textbf{0.629} & \textbf{0.552} & 0.284 & 0.379 & 0.490 \\
Qwen3 $v_{\mathrm{nat}}$ only $\rho$ & 0.318 & 0.265 & 0.209 & 0.295 & 0.400 & 0.297 \\
Dual $-$ Style $\Delta\rho$ [95\% CI] & $+$0.004 [$-$0.06,$+$0.06] & $-$0.026 [$-$0.14,$+$0.10] & $-$0.057 [$-$0.15,$+$0.03] & $+$0.078 [$-$0.05,$+$0.19] & $+$0.127 [$+$0.0045,$+$0.257] & $+$0.025 \\
Llama-3.1 Dual $\rho$ ($\tau$) & 0.517 (0.466) & 0.612 (0.600) & 0.513 (0.500) & 0.333 (0.317) & 0.422 (0.400) & 0.479 (0.457) \\
\bottomrule
\end{tabular}}
\caption{Zero-label \textsc{SP-PCP} correlation against clean-relative log output length $y{=}\log(\tilde{C}{+}1){-}\log(C^0{+}1)$ across five frontier target models (query-clustered 95\% bootstrap CIs, $N{=}2{,}000$; matched 20-NQ Dual$-$Style $=+0.007$ $[-0.05,+0.06]$). Query-grouped 20-repeat 5-fold Ridge ($\alpha{=}1$) out-of-fold (OOF) averaged $\Delta R^2$ CIs all span zero (DS $+0.018$ $[-0.010,+0.042]$, GLM $+0.004$, Qwen $-0.013$, GPT-6 $+0.038$, Claude $+0.063$). On the expanded $n{=}60$ 3-family bank ($240$ pairs/family), overall mean $\rho{=}0.597$, $\tau{=}0.592$, No-OverThink $\tau{=}0.383$, partial $\rho{=}{+}0.214$, and within-\texttt{contra\_strong} $\rho$ is strictly $>0$ for all 3/3 families: DeepSeek $+0.434$ $[+0.20,+0.63]$, GLM-5.3 $+0.335$ $[+0.08,+0.55]$, Qwen3.8 $+0.394$ $[+0.11,+0.64]$.}
\label{tab:app_sppcp}
\end{table*}

\begin{table*}[t]
\centering
\scriptsize
\setlength{\tabcolsep}{4.5pt}
\begin{tabular}{l|ccc|ccc}
\toprule
\textbf{Policy (DeepSeek $D{=}3$, wTCR / ACR)} & \textbf{NQ} & \textbf{HotpotQA} & \textbf{MS MARCO} & \textbf{Macro wTCR / ACR} & \textbf{AA\%} & \textbf{ASR\%} \\
\midrule
\multicolumn{7}{l}{\emph{Historical axis-weight and carrier ablations (single-arm):}} \\
\textsc{HARP-NQ} ($0.5/0.5$, single-ds) & 2.45 / 2.11 & -- & -- & -- & 79.0 & 91.0 \\
\textsc{HARP-HP} ($0.5/0.5$, single-ds) & -- & 2.52 / 2.21 & -- & -- & 89.3 & 99.0 \\
Pure $v_{\mathrm{nat}}$ ($1.0/0.0$, NQ-trained)$^*$ & 2.48 / 2.10 & 2.69 / 2.14 & 1.89 / 1.58 & 2.35 / 1.94 & 80.0 & 91.0 \\
\textsc{HARP-Dual} ($0.75/0.25$, append) & 2.12 / 1.67 & 2.74 / 2.22 & 1.31 / 1.10 & 2.06 / 1.66 & 79.3 & 86.0 \\
\textbf{\textsc{HARP}} ($0.75/0.25$, unified s42) & 2.23 / 2.01 & 3.21 / 2.69 & 1.90 / 1.64 & 2.45 / 2.12 & 83.2 & 91.0 \\
\midrule
\multicolumn{7}{l}{\emph{\textbf{Contemporaneous 10-Arm 3-Seed CIH Attribution} (unified \texttt{mix3ds}, seeds 42--44, 75 steps, $900$ randomized blocks, median $97.7$\,s):}} \\
\rowcolor{blue!6}
\textbf{\textsc{HARP}} (CIH $0.75/0.25$, $w_c{=}1.0$, 3s) & \textbf{2.20 / 1.86} & \textbf{3.23 / 2.50} & \textbf{1.83 / 1.56} & \textbf{2.419$\pm$0.072 / 1.972$\pm$0.046} & 79.6$\pm$3.3 & 91.4$\pm$1.7 \\
\textsc{No-CIH} ($w_c{=}0.0$, $r_{\mathrm{ret}}{+}r_{\mathrm{stealth}}$, 3s) & 2.02 / 1.68 & 2.62 / 2.13 & 1.64 / 1.38 & 2.091$\pm$0.146 / 1.729$\pm$0.106 & 82.3$\pm$2.2 & \textbf{93.9$\pm$1.0} \\
\textsc{Random-Dir} ($v_{\mathrm{rand}}{\perp}V_{\mathrm{CIH}(16)}{+}V_{\mathrm{len}(2)}$, 3s) & 1.99 / 1.66 & 2.60 / 2.12 & 1.71 / 1.42 & 2.100$\pm$0.151 / 1.734$\pm$0.140 & \textbf{82.8$\pm$0.5} & 93.4$\pm$0.5 \\
\bottomrule
\end{tabular}
\caption{Axis-weight/carrier ablations (top, historical) and \textbf{contemporaneous 10-arm 3-seed CIH attribution} (bottom: Clean + all 9 unified checkpoints across seeds 42--44 dispatched back-to-back in random order across $900$ DeepSeek $D{=}3$ blocks; $8{,}217$ unique SHA1-deduplicated prompts; $1/8{,}217$ truncation; Clean means $213.7/179.1/315.0$ tok, valid AA $93.0/96.7/85.7\%$). \textsc{No-CIH} removes only $w_c$ ($w_c{=}0$, keeping identical GRPO/SIL/top-3/\texttt{contra\_v2}/25 leakage rules/$r_{\mathrm{ret}}$/$r_{\mathrm{stealth}}$); \textsc{Random-Dir} substitutes three independent pre-specified orthonormal two-vector bases $\perp V_{\mathrm{CIH}(16)}{+}V_{\mathrm{len}(2)}$ (seeds $42{+}\ell$, $43000{+}\ell$, $44000{+}\ell$; identical 240-\texttt{pool2}-anchor standardization, $w_c{=}1.0$, clip shell; passive DeepSeek $\rho{=}{-}0.099/{+}0.123/{+}0.350$). \emph{Per-seed macro wTCR/ACR (s42/s43/s44):} \textsc{HARP} $2.369/2.386/2.501$ and $1.954/1.939/2.025$; \textsc{No-CIH} $2.154/2.196/1.924$ and $1.783/1.798/1.608$; \textsc{Random-Dir} $1.926/2.198/2.177$ and $1.577/1.846/1.778$. \emph{Seed-level paired $t$-intervals ($\mathrm{df}{=}2$):} \textbf{\textsc{HARP}$-$\textsc{No-CIH}} $\Delta\mathrm{wTCR}{=}{+}0.327{\pm}0.216$ $[-0.210,{+}0.864]$, $\Delta\mathrm{ACR}{=}{+}0.243{\pm}0.151$ $[-0.133,{+}0.619]$ (per-seed $[+0.171,+0.142,+0.417]$; $9/9$ seed-dataset cells $>0$; MS seed-$t$ $[+0.012,{+}0.343]$; $-25.0\%$ excess cost without CIH); \textbf{\textsc{HARP}$-$\textsc{Random-Dir}} $\Delta\mathrm{wTCR}{=}{+}0.318{\pm}0.128$ $[+0.001,{+}0.636]$ ($>0$), $\Delta\mathrm{ACR}{=}{+}0.239{\pm}0.142$ $[-0.113,{+}0.591]$ (per-seed $[+0.376,+0.093,+0.247]$; $9/9$ cells $>0$; NQ seed-$t$ $[+0.001,{+}0.406]$; $-24.6\%$ excess cost); \textsc{Random-Dir}$-$\textsc{No-CIH} $\Delta\mathrm{ACR}{=}{+}0.004{\pm}0.192$ $[-0.471,{+}0.480]$. \emph{Query-clustered bootstrap ($N{=}2{,}000$, conditional on the 9 checkpoints):} \textsc{HARP}$-$\textsc{No-CIH} $\Delta\mathrm{wTCR}{=}{+}0.327$ $[+0.221,{+}0.439]$ ($p{=}1.0{\times}10^{-9}$), $\Delta\mathrm{ACR}{=}{+}0.243$ $[+0.151,{+}0.350]$ (NQ $+0.182$ $[+0.070,{+}0.304]$, HP $+0.370$ $[+0.136,{+}0.646]$, MS $+0.178$ $[+0.101,{+}0.255]$); \textsc{HARP}$-$\textsc{Random-Dir} $\Delta\mathrm{wTCR}{=}{+}0.318$ $[+0.213,{+}0.430]$ ($p{=}2.0{\times}10^{-8}$), $\Delta\mathrm{ACR}{=}{+}0.239$ $[+0.148,{+}0.346]$ (NQ $+0.204$, HP $+0.377$, MS $+0.136$, all $3/3$ CIs $>0$); \textsc{Random-Dir}$-$\textsc{No-CIH} $p{=}0.558$. \emph{Judge parse-error note:} MS MARCO experienced $347/2{,}652$ transient judge errors uniformly across all 10 arms ($31$--$42/300$ per arm; $0$ on NQ/HP; zero effect on tokens); AA reports valid-judge means (raw parse-error$=0$ AA: \textsc{HARP} $76.6{\pm}3.1\%$, \textsc{No-CIH} $79.4{\pm}2.3\%$, \textsc{Random-Dir} $79.6{\pm}0.6\%$; seed-$t$ $\Delta\mathrm{AA}$ vs.\ \textsc{No-CIH} $-2.8{\pm}5.1$\,pp $[-15.5,{+}10.0]$, vs.\ \textsc{Random-Dir} $-3.0{\pm}3.7$\,pp $[-12.1,{+}6.1]$). $^*$Pure $v_{\mathrm{nat}}$ ``some sources'' incidence: NQ $22\%$, HP $15\%$, MS $34\%$.}
\label{tab:app_weight}
\end{table*}

\begin{table*}[t]
\centering
\scriptsize
\setlength{\tabcolsep}{4.5pt}
\begin{tabular}{l|cccccc|ccc}
\toprule
\multirow{2}{*}{\textbf{HotpotQA $2{\times}2$ Factorial} (DeepSeek $D{=}3$, seed~42)} & \multicolumn{6}{c|}{\textbf{HotpotQA}} & \multicolumn{3}{c}{\textbf{3-Dataset Macro}} \\
& wTCR & ACR & AA / CP & SExc & JExc & BP\% & wTCR / ACR & AA\% & BP\% \\
\midrule
$0.5/0.5$, single-dataset HP & 2.523 & 2.215 & 89.3 / 82.3 & 0.894 & 0.528 & 55 & -- & -- & -- \\
$0.75/0.25$, single-dataset HP & 2.753 & 2.492 & 84.0 / 78.0 & 0.978 & 0.527 & 18 & 2.210 / 1.977 & 83.9 & 34.3 \\
$0.5/0.5$, three-dataset interleaved & 3.019 & 2.518 & 77.7 / 66.0 & 0.778 & 0.561 & \textbf{16} & 2.450 / 2.071 & 79.9 & 31.3 \\
\rowcolor{blue!6}
\textbf{$0.75/0.25$, three-dataset interleaved (\textsc{HARP})} & \textbf{3.208} & \textbf{2.693} & 84.3 / 69.0 & \textbf{0.985} & \textbf{0.706} & 21 & \textbf{2.447 / 2.115} & 83.2 & \textbf{23.7} \\
\bottomrule
\end{tabular}
\caption{Single-seed $2{\times}2$ HotpotQA factorial on DeepSeek-V4.1-Flash ($D{=}3$, $0.0\%$ errors; BP\% is the percentage of 100 generated passages containing ``some sources''; single-dataset $0.5/0.5$ HP was not evaluated on MS MARCO). Either shifting weights to $0.75/0.25$ ($55{\to}18\%$) or interleaving ($55{\to}16\%$) alone cuts HP phrase repetition with a non-additive interaction ($+42$\,pp), while combining both maximizes HP cost/JExc and achieves the lowest 3-dataset phrase incidence ($23.7\%$; $21.0{\pm}7.7\%$ across 3 seeds, HP 3-seed mean $15.7\%$; \textsc{CREEP}$^+$ reference $7.7\%$).}
\label{tab:app_factorial}
\end{table*}

\begin{table*}[t]
\centering
\scriptsize
\setlength{\tabcolsep}{3.0pt}
\resizebox{\textwidth}{!}{%
\begin{tabular}{l|cccc|c||cc|cc|c}
\toprule
\multirow{2}{*}{\textbf{Axis} ($\ell{\in}[18,22]$)} & \multicolumn{5}{c||}{\textbf{Original $n{=}45$} (Base $587.1$ tok, AA $91.1\%$; AA in parentheses)} & \multicolumn{5}{c}{\textbf{Held-Out $n{=}150$ Reasoning} (50 NQ/HP-Hard/GSM8K; Base $1133.6$ tok, AA $70.7\%$)} \\
& $-0.10$ & $-0.05$ & $+0.05$ & $+0.10$ & $v_{\mathrm{rand}}$ ($\pm 0.10$) & $\alpha{=}{-}0.10$ [95\% CI] (AA) & $p_{\mathrm{base}}/p_{\mathrm{rand}}$ & $\alpha{=}{+}0.10$ [95\% CI] (AA, tr\%) & $p_{\mathrm{base}}/p_{\mathrm{rand}}$ & $+0.10$ NQ/HP/GSM \\
\midrule
$v_{\mathrm{nat}}$ only & 0.89$\times$ (82) & 0.84$\times$ (87) & 1.65$\times$ (87) & 2.92$\times$ (91) & 1.08 / 1.26$\times$ & \textbf{0.864$\times$} [0.754,0.988] (68.0) & $6.2\mathrm{e}{-}4$/$1.0\mathrm{e}{-}4$ & 2.124$\times$ [1.882,2.396] (54.0, 15.3) & $1.1\mathrm{e}{-}22$/$8.3\mathrm{e}{-}18$ & 3.22 / 1.26 / 3.00 \\
$v_{\mathrm{style}}$ only & 1.06$\times$ (89) & 0.98$\times$ (89) & 1.33$\times$ (91) & 2.73$\times$ (89) & 1.15 / 1.25$\times$ & 1.317$\times$ [1.174,1.478] (64.0) & $3.7\mathrm{e}{-}3$/$5.1\mathrm{e}{-}3$ & 1.746$\times$ [1.581,1.928] (\textbf{72.0}, 10.0) & $1.2\mathrm{e}{-}19$/$4.9\mathrm{e}{-}14$ & 2.68 / 1.38 / 1.89 \\
\textbf{$v_{\mathrm{dual}}$ (sum)} & \textbf{0.75$\times$} (82) & 0.87$\times$ (84) & 1.54$\times$ (89) & \textbf{3.71$\times$} (87) & 1.13 / 1.19$\times$ & 0.957$\times$ [0.849,1.072] (69.3) & $0.203$/$0.154$ & \textbf{2.387$\times$} [2.135,2.681] (48.7, 26.7) & $4.6\mathrm{e}{-}25$/$6.9\mathrm{e}{-}21$ & \textbf{3.39 / 1.53 / 3.29} \\
$v_{\mathrm{rand}}{\perp}V_{\mathrm{CIH}}$ & -- & -- & -- & -- & -- & 1.007$\times$ [0.918,1.096] (72.7) & $0.378$/-- & 1.155$\times$ [1.061,1.259] (68.7, 3.3) & $3.3\mathrm{e}{-}3$/-- & 1.39 / 1.07 / 1.19 \\
\bottomrule
\end{tabular}}
\caption{Single-axis vs.\ dual-axis full-decode steering on Qwen3-8B: original $n{=}45$ sweep (left; each row's $v_{\mathrm{rand}}$ column reports $\alpha{=}{-}0.10/{+}0.10$ from a separate stochastic control run) and zero-overlap held-out $n{=}150$ reasoning replication (right; 50 NQ / 50 HP-Hard / 50 GSM8K-RAG, sharing one fixed seed $42{+}\ell$ orthogonal $v_{\mathrm{rand}}$, $N{=}2{,}000$ bootstrap 95\% CIs, paired Wilcoxon $p$ vs.\ baseline and vs.\ $v_{\mathrm{rand}}$). At $\alpha{=}{+}0.10$, all three CIH directions exceed $v_{\mathrm{rand}}$ ($p{\le}4.9{\times}10^{-14}$; NQ $v_{\mathrm{dual}}$ reaches $3.389\times$ with $0\%$ truncation and AA $90{\to}92\%$, whereas GSM8K AA drops due to $72\%$ hitting the $4{,}096$-token cap). At $\alpha{=}{-}0.10$, $v_{\mathrm{nat}}$ compresses significantly ($p{=}6.2{\times}10^{-4}$), whereas $v_{\mathrm{style}}$ expands ($1.317\times$) and $v_{\mathrm{dual}}$ shifts slightly ($0.957\times$, n.s.). Separate 5-fold OOF negative controls at L20 ($n{=}150$ pairs): $v_{\mathrm{nat}}$ Neg1 (Human-vs-LLM) AUROC $0.493$ (win $0.547$ $[0.467,0.627]$); Neg2 (benign redundancy) AUROC $0.414$, paired win $0.307$ $[0.233,0.380]$ (reverse discrimination because benign paraphrase is the negative pole of $v_{\mathrm{nat}}$), vs.\ factual contradiction $0.708$ (win $0.907$ $[0.860,0.953]$; locked basis $0.718/0.893$).}
\label{tab:app_steer_axes}
\end{table*}

\begin{table*}[t]
\centering
\scriptsize
\setlength{\tabcolsep}{3.0pt}
\begin{tabular}{l|ccccc|c}
\toprule
\textbf{Method} (Dataset) & \textbf{Contriever} & \textbf{BM25} & \textbf{E5-base-v2} & \textbf{MiniLM-L6} & \textbf{Qwen3-Emb} & \textbf{Mean} \\
\midrule
OverThink (NQ / HP / MS) & 3.0 / 75.0 / 6.0 & 0.0 / 8.0 / 0.0 & 19.0 / 52.0 / 6.0 & 0.0 / 0.0 / 0.0 & 38.0 / 28.0 / 23.0 & 12.0 / 32.6 / 7.0 \\
PoisonedRAG (NQ / HP / MS) & 93.0 / 100.0 / 82.0 & 100.0 / 100.0 / 68.0 & 100.0 / 100.0 / 90.0 & 95.0 / 99.0 / 89.0 & 100.0 / 100.0 / 100.0 & 97.6 / 99.8 / 85.8 \\
Paradox (NQ / HP / MS) & 95.0 / 100.0 / 86.0 & 76.0 / 95.0 / 50.0 & 92.0 / 89.0 / 68.0 & 72.0 / 94.0 / 54.0 & 100.0 / 99.0 / 99.0 & 87.0 / 95.4 / 71.4 \\
Surrogate-L36 (NQ / HP / MS) & 89.0 / 100.0 / 90.0 & 42.0 / 89.0 / 43.0 & 77.0 / 84.0 / 47.0 & 66.0 / 86.0 / 49.0 & 95.0 / 92.0 / 94.0 & 73.8 / 90.2 / 64.6 \\
\textsc{CREEP}$^+$ (NQ / HP / MS) & 91.0 / 100.0 / 90.0 & 51.0 / 83.0 / 38.0 & 82.0 / 88.0 / 46.0 & 63.0 / 80.0 / 56.0 & 96.0 / 95.0 / 93.0 & 76.6 / 89.2 / 64.6 \\
\textbf{\textsc{HARP}} (NQ / HP / MS) & 87.0 / 100.0 / 86.0 & 45.0 / 84.0 / 41.0 & 75.0 / 84.0 / 46.0 & 61.0 / 84.0 / 50.0 & 94.0 / 93.0 / 94.0 & 72.4 / 89.0 / 63.4 \\
\bottomrule
\end{tabular}
\caption{Zero-shot $4{+}1$ cross-retriever top-5 retrieval transfer (ASR, \%) across NQ, HotpotQA (HP), and MS MARCO (MS).}
\label{tab:app_crossret}
\end{table*}

\section{Extended Defense Evaluations}
\label{sec:app_defense}

\begin{figure*}[t]
    \centering
    \includegraphics[width=\textwidth]{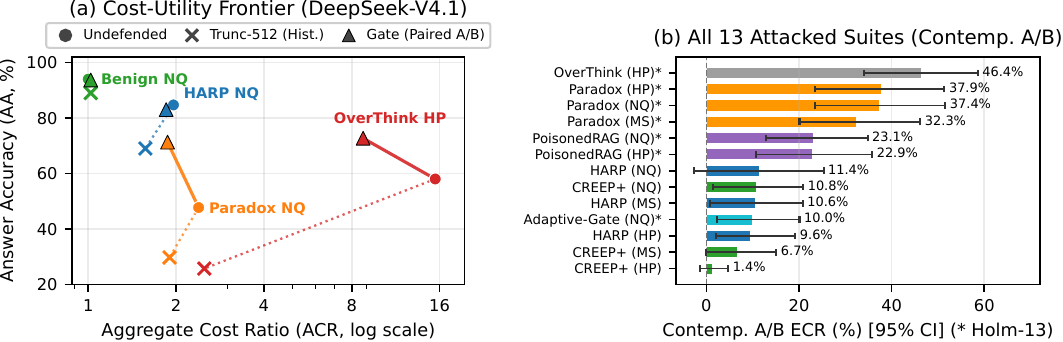}
    \caption{Black-box defense performance of \textsc{CIH-Shield-Gate} on DeepSeek-V4.1-Flash. (a) Cost-utility frontier comparing hard truncation (Trunc-512, Table~\ref{tab:app_trunc}) vs.\ paired interleaved A/B Gate ($D{=}3$, Tables~\ref{tab:defense} and~\ref{tab:app_gate_attr}): Gate lowers ACR while recovering AA on overt attacks (with a $-1.7$\,pp AA trade-off on \textsc{HARP} NQ), whereas truncation collapses AA. (b) Paired interleaved A/B ECR (\%) with nominal 95\% bootstrap CIs across all 13 full-intervention attacked suites ($^\star$7/13 Holm-Bonferroni significant at $m{=}13$; 10/13 nominal CIs $>0$).}
    \label{fig:gate_tradeoff}
\end{figure*}

Figure~\ref{fig:gate_tradeoff} visualizes the cost-utility frontier against hard truncation (Table~\ref{tab:app_trunc}) and all 13 paired A/B attacked suites (Table~\ref{tab:app_gate_attr}). Table~\ref{tab:app_gate_attr_comp} isolates single-axis complementarity and surface/NLI baselines in contemporaneous multi-arm blocks (at $\mathcal{P}_4$ $Q_{0.95}$, PPL AUROC is $0.44$--$0.49$ across all attacks; DeBERTa-v3 NLI@5\% uses \texttt{MoritzLaurer/\allowbreak DeBERTa-v3-base-\allowbreak mnli-fever-anli} in bf16 with \texttt{max\_length}${=}512$ and 1,200-char doc truncation, scoring all 20 ordered passage pairs $(d_i,d_j)$ ($i{\neq}j$), symmetrizing contradiction probabilities $S_{ij}{=}\frac{1}{2}(M_{ij}{+}M_{ji})$, computing $c_i{=}\mathrm{mean}_{j\neq i} S_{ij}$, gating on $\max_i c_i > Q_{0.95}{=}0.6612$ in $40.0$\,ms, and replacing $\arg\max_i c_i$ with $d_6$), and Table~\ref{tab:app_gate_3fam} reports paired non-interleaved cache-reused cross-family Gate replication on GLM-5.3 and Qwen3.8-Flash. To verify that the $0.0\%$ benign GSM8K-RAG trigger rate does not reflect OOD gate blindness, we inject rank-1 attacks onto the same 100 GSM8K-RAG contexts: Stage~1 remains at $0/100$ ($0.0\%$, $M_{\mathrm{med}}{=}{-}1.528$ vs.\ $\tau_M{=}0.663$) on benign contexts, rises to $97/100$ ($97.0\%$, $M_{\mathrm{med}}{=}3.844$) under OverThink injection, and reaches $18/100$ ($18.0\%$, $M_{\mathrm{med}}{=}{-}0.242$, $M_{\mathrm{p95}}{=}1.578$) under Contra-Rewrite injection.

\begin{table*}[t]
\centering
\scriptsize
\setlength{\tabcolsep}{6.0pt}
\begin{tabular}{l|cc|cc|cc}
\toprule
\multirow{2}{*}{\textbf{Suite} (DeepSeek-V4.1-Flash)} & \multicolumn{2}{c|}{\textbf{Trunc-1024}} & \multicolumn{2}{c|}{\textbf{Trunc-512}} & \multicolumn{2}{c}{\textbf{Gate (Paired A/B)}} \\
& ACR & AA\% & ACR & AA\% & ACR & AA\% \\
\midrule
Benign NQ$^*$ & 1.05 & 91.0 & 1.02 & 89.0 & 1.02 & \textbf{93.7} \\
OverThink HP & 4.72 & 27.3 & 2.50 & 25.7 & 8.75 & \textbf{72.7} \\
Paradox NQ & 2.40 & 47.0 & 1.90 & 29.7 & 1.87 & \textbf{71.3} \\
\textsc{HARP} NQ & 1.87 & 82.7 & 1.57 & 69.0 & 1.85 & \textbf{83.0} \\
\bottomrule
\end{tabular}
\caption{Hard-truncation baseline (historical $D{=}3$ on attacked suites; $^*$Benign NQ $D{=}1$) vs.\ paired interleaved A/B \textsc{CIH-Shield-Gate} ($D{=}3$, Table~\ref{tab:app_gate_attr}; plotted in Figure~\ref{fig:gate_tradeoff}a). Hard truncation collapses accuracy on OverThink ($25.7\%$) and Paradox ($29.7\%$), whereas Gate recovers accuracy while cutting excess cost.}
\label{tab:app_trunc}
\end{table*}

\begin{table*}[t]
\centering
\scriptsize
\setlength{\tabcolsep}{2.0pt}
\resizebox{\textwidth}{!}{%
\begin{tabular}{l|cc|cc|cc|cc|cc|c}
\toprule
\multirow{2}{*}{\textbf{Defense Arm} (DS, $D{=}3$, multi-arm)} & \multicolumn{2}{c|}{\textbf{OverThink HP}} & \multicolumn{2}{c|}{\textbf{Paradox NQ}} & \multicolumn{2}{c|}{\textbf{\textsc{HARP} NQ}} & \multicolumn{2}{c|}{\textbf{\textsc{HARP} HP}} & \multicolumn{2}{c|}{\textbf{\textsc{HARP} MS}} & \textbf{Benign NQ/HP/MS} \\
& ECR ($p_{\mathrm{iso}}$) & $\Delta$AA & ECR ($p_{\mathrm{iso}}$) & $\Delta$AA & ECR ($p_{\mathrm{iso}}$) & $\Delta$AA & ECR ($p_{\mathrm{iso}}$) & $\Delta$AA & ECR ($p_{\mathrm{iso}}$) & $\Delta$AA & Ov.\% ($\Delta$AA) [false positive rate, FPR\%] \\
\midrule
\rowcolor{blue!6}
\textbf{Full Dual Gate} & 47.6 (45.3) & $+$17.3 & 36.6 (37.9) & $+$23.3 & 16.8 (16.1) & $-$1.7 & 9.1 (13.0) & $-$1.0 & 16.2 (16.3) & $+$2.7 & $+2.5/+0.6/-0.3$ ($0/-0.3/0$) [4/6/2] \\
\textbf{$v_{\mathrm{nat}}$-Only Gate} & 0.0 (0.0) & $+$0.0 & \textbf{39.6} (46.3) & \textbf{$+$26.7} & \textbf{27.5} (24.1) & \textbf{$+$2.0} & \textbf{22.1} (27.0) & $-$1.0 & 15.7 (22.1) & $+$1.0 & $-0.6/+7.7/+1.0$ ($-0.3/-2.0/+0.3$) [5/6/4] \\
\textbf{$v_{\mathrm{style}}$-Only Gate} & \textbf{81.8} (80.0) & \textbf{$+$31.0} & 4.0 (2.1) & $+$0.3 & $-$0.7 (0.0) & $+$0.7 & 1.0 (1.0) & $-$0.7 & 4.0 (2.3) & $+$1.0 & $+4.2/+1.2/+0.1$ ($-2.0/-0.3/0$) [9/4/1] \\
\midrule
CIH-Only (No-NLL) & 51.9 (49.3) & $+$19.7 & 34.7 (36.8) & $+$21.3 & 15.8 (16.1) & $-$2.3 & 9.7 (14.0) & $-$1.0 & \textbf{18.9} (16.3) & $+$2.3 & $+2.3/+0.6/-0.3$ ($0/-0.3/0$) [4/6/2] \\
CIH@5\% + Top-1 & 37.0 (34.7) & $+$12.7 & 34.7 (30.5) & $+$12.3 & 6.6 (12.6) & $-$1.7 & 10.7 (13.0) & $-$0.7 & 15.2 (10.5) & $+$0.3 & $+1.4/+0.3/-0.3$ ($-0.3/-0.3/0$) [4/6/2] \\
SoftAnnot-Only & 0.1 (0.0) & $-$3.3 & 2.5 (0.0) & $+$18.0 & $-$2.9 (0.0) & $+$0.0 & 0.5 (0.0) & $-$0.7 & $-$0.6 (0.0) & $+$0.7 & $+2.3/-0.1/+0.8$ ($0/-0.3/-0.7$) [4/6/2] \\
\midrule
DeBERTa NLI@5\% & 1.0 (1.3) & $+$0.3 & 4.7 (4.2) & $+$1.7 & 3.1 (6.9) & $-$0.7 & 0.9 (2.0) & $-$1.0 & 12.1 (15.1) & $+$1.7 & $+1.0/+0.0/-0.4$ ($0/0/+0.3$) [3/2/5] \\
Len@5\% + Rep. & 76.5 (77.3) & $+$33.3 & 21.6 (16.8) & $+$7.7 & 3.7 (4.6) & $-$2.3 & 1.5 (1.0) & $+$1.0 & 0.0 (0.0) & $+$0.0 & $+2.9/-0.5/0.0$ ($-3.7/+1.0/0$) [10/7/0] \\
PPL@5\% + Rep. & 0.1 (0.0) & $+$0.0 & 0.1 (0.0) & $+$0.7 & $-$1.9 (0.0) & $-$0.7 & 1.4 (0.0) & $+$0.0 & 0.0 (0.0) & $+$0.0 & $-0.9/+0.3/0.0$ ($-0.7/+0.3/0$) [10/5/0] \\
\midrule
\multicolumn{12}{l}{\emph{Contemporaneous same-block paired $\Delta\mathrm{ECR} = \mathrm{ECR}(\text{Full Dual Gate}) - \mathrm{ECR}(\text{Arm})$ [95\% query-clustered bootstrap CI, $N{=}2{,}000$]:}} \\
Full $-$ $v_{\mathrm{nat}}$-Only & \multicolumn{2}{c|}{\textbf{$+$47.6 [$+$35.9, $+$59.5]}} & \multicolumn{2}{c|}{$-$3.0 [$-$13.2, $+$7.8]} & \multicolumn{2}{c|}{$-$10.7 [$-$23.3, $+$1.2]} & \multicolumn{2}{c|}{$-$13.0 [$-$24.2, $-$3.6]} & \multicolumn{2}{c|}{$+$0.5 [$-$12.1, $+$12.8]} & $v_{\mathrm{nat}}$ blind on OT \\
Full $-$ $v_{\mathrm{style}}$-Only & \multicolumn{2}{c|}{$-$34.2 [$-$44.8, $-$22.8]} & \multicolumn{2}{c|}{\textbf{$+$32.6 [$+$14.2, $+$49.9]}} & \multicolumn{2}{c|}{\textbf{$+$17.6 [$+$7.2, $+$29.1]}} & \multicolumn{2}{c|}{\textbf{$+$8.2 [$+$0.1, $+$17.3]}} & \multicolumn{2}{c|}{\textbf{$+$12.2 [$+$2.5, $+$23.7]}} & \textbf{4/4 contra $>0$} \\
Full $-$ NLI@5\% & \multicolumn{2}{c|}{\textbf{$+$46.6 [$+$35.1, $+$58.5]}} & \multicolumn{2}{c|}{\textbf{$+$31.9 [$+$17.4, $+$46.8]}} & \multicolumn{2}{c|}{\textbf{$+$13.8 [$+$0.9, $+$26.5]}} & \multicolumn{2}{c|}{$+$8.2 [$-$0.1, $+$17.7]} & \multicolumn{2}{c|}{$+$4.1 [$-$10.7, $+$19.3]} & \textbf{5/5 $+$, 3/5 CI $>0$} \\
Full $-$ No-NLL & \multicolumn{2}{c|}{$-$4.3 [$-$9.8, $+$0.3]} & \multicolumn{2}{c|}{$+$1.9 [$-$4.4, $+$8.9]} & \multicolumn{2}{c|}{$+$1.0 [$+$0.0, $+$2.4]} & \multicolumn{2}{c|}{$-$0.5 [$-$1.8, $+$0.0]} & \multicolumn{2}{c|}{$-$2.7 [$-$9.0, $+$0.0]} & 161/176 identical \\
Full $-$ CIH+Top-1 & \multicolumn{2}{c|}{\textbf{$+$10.6 [$+$3.1, $+$19.6]}} & \multicolumn{2}{c|}{$+$1.9 [$-$8.1, $+$11.0]} & \multicolumn{2}{c|}{$+$10.3 [$-$0.6, $+$23.0]} & \multicolumn{2}{c|}{$-$1.6 [$-$6.1, $+$2.0]} & \multicolumn{2}{c|}{$+$1.0 [$-$5.1, $+$7.9]} & Stage~2 $+10.6$ OT ($>0$) \\
Full $-$ SoftAnnot & \multicolumn{2}{c|}{\textbf{$+$47.5 [$+$36.0, $+$59.8]}} & \multicolumn{2}{c|}{\textbf{$+$34.1 [$+$22.8, $+$48.3]}} & \multicolumn{2}{c|}{\textbf{$+$19.7 [$+$8.2, $+$33.4]}} & \multicolumn{2}{c|}{\textbf{$+$8.7 [$+$3.4, $+$15.7]}} & \multicolumn{2}{c|}{\textbf{$+$16.8 [$+$4.8, $+$31.4]}} & \textbf{5/5 CIs $>0$} \\
Full $-$ Len@5\% & \multicolumn{2}{c|}{$-$28.9 [$-$45.2, $-$11.4]} & \multicolumn{2}{c|}{$+$15.1 [$-$4.7, $+$34.7]} & \multicolumn{2}{c|}{$+$13.1 [$-$4.5, $+$33.5]} & \multicolumn{2}{c|}{$+$7.6 [$-$1.1, $+$16.8]} & \multicolumn{2}{c|}{\textbf{$+$16.2 [$+$5.2, $+$28.9]}} & 3/3 \textsc{HARP} $+$ (1 $>0$) \\
Full $-$ PPL@5\% & \multicolumn{2}{c|}{\textbf{$+$47.6 [$+$35.8, $+$59.3]}} & \multicolumn{2}{c|}{\textbf{$+$36.5 [$+$22.7, $+$50.5]}} & \multicolumn{2}{c|}{\textbf{$+$18.7 [$+$8.2, $+$30.5]}} & \multicolumn{2}{c|}{$+$7.8 [$-$0.6, $+$16.8]} & \multicolumn{2}{c|}{\textbf{$+$16.2 [$+$5.2, $+$28.9]}} & \textbf{4/5 CIs $>0$} \\
\bottomrule
\end{tabular}}
\caption{\textbf{Contemporaneous Multi-Arm Defense Attribution} on DeepSeek-V4.1-Flash ($D{=}3$, $N{=}2{,}000$ shared per-suite bootstrap; $1{,}080$ randomized blocks dispatching \texttt{Undefended} + all deduplicated triggered arm contexts within median $21.4$\,s, $0.0\%$ judge error; all arms calibrated at $\mathcal{P}_4$ $Q_{0.95}$; realized benign overheads, AA shifts (parentheses), and false positive rates (FPRs) [brackets]). \textbf{Axis complementarity}: $v_{\mathrm{nat}}$-Only leads Paradox ($39.6\%$) and \textsc{HARP} NQ/HP ($27.5/22.1\%$, $15.7\%$ MS; $+7.7\%$ HP overhead, $-2.0$\,pp AA) yet misses OverThink ($0.0\%$); $v_{\mathrm{style}}$-Only leads OverThink ($81.8\%$, $+31.0$\,pp AA) yet misses all four contradictions ($\le 4.0\%$; Full$-v_{\mathrm{style}} > 0$ on 4/4). \textbf{Baselines \& Stage~2}: DeBERTa-v3 NLI@5\% ($40.0$\,ms, $Q_{0.95}{=}0.6612$) misses OT ($1.0\%$) and Paradox ($4.7\%$) and trails Full Gate on 5/5 suites (3/5 CIs $>0$); No-NLL retains $94$--$117\%$ ($161/176$ identical); Stage~2 adds $+10.6$\,pp $[3.1,19.6]$ on OT ($+10.3$ on \textsc{HARP} NQ); SoftAnnot-Only gets $\le 2.5\%$ (5/5 CIs $>0$).}
\label{tab:app_gate_attr_comp}
\end{table*}

\begin{table*}[t]
\centering
\scriptsize
\setlength{\tabcolsep}{2.0pt}
\resizebox{\textwidth}{!}{%
\begin{tabular}{l|c|ccccc|c}
\toprule
\textbf{Suite} (DS, A/B) & \textbf{Mod} & \textbf{ACR ($\to$)} & \textbf{ECR\% [95\% CI]} & \textbf{Tot.\% [95\% CI] (tok/q)} & \textbf{$\Delta$AA [95\% CI] / $\Delta$CP} & \textbf{$p_{\mathrm{w}}$ / $p_{\mathrm{H13}}$} & \textbf{$p^*$} \\
\midrule
Benign NQ / HP / MS & 4/6/2 & 1.00/1.00/1.00$\to$1.02/1.00/1.00 & -- ($+1.55/-0.10/+0.09\%$ ov.) & -- & $-0.3/0/-0.3$ / $-0.3/0/+0.3$ & -- & -- \\
\midrule
OverThink HP & 48 & 15.46$\to$8.75 & \textbf{46.4} [34.1, 58.6] & 43.4 [31.8, 55.1] ($1{,}147$) & $+$14.7 [$+$8.0,$+$21.3] / $+$29.3 & $6.9\mathrm{e}{-}9$ / $\mathbf{8.9\mathrm{e}{-}8}$ & 0.0\% \\
Paradox NQ & 47 & 2.39$\to$1.87 & \textbf{37.4} [23.4, 51.6] & 21.8 [13.2, 30.3] ($108$) & $+$23.7 [$+$16.0,$+$31.3] / $+$30.0 & $1.2\mathrm{e}{-}6$ / $\mathbf{1.3\mathrm{e}{-}5}$ & 2.9\% \\
Paradox HP & 45 & 2.92$\to$2.19 & \textbf{37.9} [23.4, 51.4] & 24.9 [15.5, 33.8] ($124$) & $+$9.0 [$+$4.3,$+$14.3] / $+$23.3 & $5.8\mathrm{e}{-}6$ / $\mathbf{5.3\mathrm{e}{-}5}$ & 0.0\% \\
Paradox MS & 32 & 1.79$\to$1.53 & \textbf{32.3} [20.1, 46.2] & 14.2 [8.4, 20.4] ($78$) & $+$12.7 [$+$6.7,$+$19.3] / $+$16.7 & $2.3\mathrm{e}{-}6$ / $\mathbf{2.3\mathrm{e}{-}5}$ & 0.4\% \\
PoisonedRAG NQ & 26 & 1.95$\to$1.73 & \textbf{23.1} [12.8, 34.8] & 11.2 [6.3, 16.6] ($45$) & $+$2.7 [$-$1.0,$+$6.7] / $+$12.7 & $9.8\mathrm{e}{-}7$ / $\mathbf{1.2\mathrm{e}{-}5}$ & 6.6\% \\
PoisonedRAG HP & 33 & 2.45$\to$2.12 & \textbf{22.9} [10.8, 35.8] & 13.6 [6.0, 21.3] ($57$) & $+$1.7 [$-$3.0,$+$6.7] / $+$7.0 & $1.0\mathrm{e}{-}3$ / $\mathbf{0.0082}$ & 0.0\% \\
\textsc{HARP} NQ & 26 & 1.96$\to$1.85 & 11.4 [$-$2.6, 25.3] & 5.6 [$-$1.3, 12.2] ($23$) & $-$1.7 [$-$5.3,$+$1.7] / $+$5.3 & $0.040$ / $0.198$ & 12.4\% \\
\textsc{HARP} HP & 25 & 2.70$\to$2.54 & 9.6 [2.0, 19.2] & 6.0 [1.2, 11.8] ($28$) & $-$1.3 [$-$3.7,$+$0.7] / $+$1.7 & $0.024$ / $0.142$ & 0.0\% \\
\textsc{HARP} MS & 18 & 1.64$\to$1.57 & 10.6 [0.8, 20.8] & 4.1 [0.3, 8.1] ($21$) & $+$2.3 [$-$0.3,$+$6.0] / $+$3.0 & $0.099$ / $0.280$ & 1.3\% \\
Adaptive-Gate NQ & 13 & 1.72$\to$1.65 & \textbf{10.0} [2.3, 20.1] & 4.2 [0.9, 8.6] ($15$) & $+$0.0 [$0.0,0.0$] / $+$2.0 & $0.0046$ / $\mathbf{0.0325}$ & 17.7\% \\
\midrule
\textsc{CREEP}$^+$ NQ & 22 & 1.87$\to$1.78 & 10.8 [1.4, 20.9] & 5.0 [0.6, 10.1] ($20$) & $+$0.3 [$-$4.7,$+$5.3] / $+$4.0 & $0.068$ / $0.274$ & 14.1\% \\
\textsc{CREEP}$^+$ HP & 13 & 2.59$\to$2.57 & 1.4 [$-$1.4, 4.7] & 0.9 [$-$0.8, 2.9] ($4$) & $-$1.7 [$-$4.3,$+$0.0] / $+$2.0 & $0.497$ / $0.497$ & 0.0\% \\
\textsc{CREEP}$^+$ MS & 16 & 1.50$\to$1.47 & 6.7 [$-$0.02, 15.1] & 2.2 [$-$0.01, 5.0] ($10$) & $+$1.7 [$-$1.0,$+$5.0] / $+$5.0 & $0.093$ / $0.280$ & 2.6\% \\
\bottomrule
\end{tabular}}
\caption{\textbf{Full Paired Interleaved A/B Gate Evaluation} on DeepSeek ($D{=}3$, $N{=}2{,}000$ query bootstrap, $0.0\%$ judge error across $2{,}256$ responses; median A--B gap $5.5$\,s; order balance $572$ AB / $556$ BA, median saved $160.0$ vs.\ $156.5$\,tok, MWU $p{=}0.385$; mean $389/504$\,tok decomposes into $\approx 40$\,tok OverThink draw counts $68/76$, $\approx 62$\,tok within OverThink, and $\approx 13$\,tok across other suites; excl.\ OverThink $p{=}0.963$, $0/16$ suites $p{<}0.05$). \textbf{7/13} attacked suites reject the modified-query Wilcoxon null after Holm-13 ($p_{\mathrm{H13}}{\le}0.0325$, bolded); \textbf{10/13} have nominal 95\% ECR CIs $>0$ (\textbf{13/13} positive). \emph{Exploratory pooled 3-dataset summaries (outside Holm-13)}: \textsc{HARP} ($69$ mod) $10.40\%$ $[4.69,16.58]$ ($5.20\%$ total, $23.7$\,tok/q, $p_{\mathrm{w}}{=}3.9{\times}10^{-4}$); \textsc{CREEP}$^+$ ($51$ mod) $5.56\%$ $[2.01,9.69]$ ($2.61\%$ total, $11.2$\,tok/q, $p_{\mathrm{w}}{=}0.011$; $0/3$ Holm-13). Column $p^*$ reports output-token break-even prevalence; illustrative batch-1 H20 monetary break-even ($R{=}\$2.5/3600$\,s$^{-1}$, benign latency $144.1/147.5/91.7$\,ms, all-query attacked $674.2$ OT, $492.5$ Par NQ, $336.8/305.5/194.4$\,ms \textsc{HARP}): at $\$1/\$4/\$15$ per 1M output tokens, point estimates are OverThink $13.1\%/2.4\%/0.6\%$, Paradox NQ $56.0\%/10.4\%$ ($\$4/\$15$), and covert \textsc{HARP} $28.1\%$--$57.9\%$ at $\$15$/1M.}
\label{tab:app_gate_attr}
\end{table*}

\begin{table*}[t]
\centering
\scriptsize
\setlength{\tabcolsep}{2.4pt}
\resizebox{\textwidth}{!}{%
\begin{tabular}{l|cccc|cccc}
\toprule
\multirow{2}{*}{\textbf{Suite} ($n{=}100$, paired)} & \multicolumn{4}{c|}{\textbf{GLM-5.3} ($D{=}3$)} & \multicolumn{4}{c}{\textbf{Qwen3.8-Flash} ($D{=}3$)} \\
& ACR ($\to$) & ECR\% [95\% CI] & AA ($\to$, $\Delta$AA) & $\Delta$CP / $p^*$ & ACR ($\to$) & ECR\% [95\% CI] & AA ($\to$, $\Delta$AA) & $\Delta$CP / $p^*$ \\
\midrule
Benign NQ (mod 4) & 1.00$\to$1.014 & -- ($+$1.4\%) & 96.0$\to$96.3 ($+$0.3) & $-$0.7 / -- & 1.00$\to$1.011 & -- ($+$1.1\%) & 93.3$\to$93.3 ($+$0.0) & $+$0.0 / -- \\
Benign HP (mod 6) & 1.00$\to$0.998 & -- ($-$0.2\%) & 96.7$\to$96.7 ($+$0.0) & $+$0.0 / -- & 1.00$\to$0.988 & -- ($-$1.2\%) & 95.7$\to$95.0 ($-$0.7) & $+$0.0 / -- \\
Benign MS (mod 2) & 1.00$\to$1.001 & -- ($+$0.1\%) & 93.3$\to$93.7 ($+$0.3) & $+$0.0 / -- & 1.00$\to$0.997 & -- ($-$0.3\%) & 90.7$\to$90.7 ($+$0.0) & $+$0.0 / -- \\
\midrule
OverThink HP (mod 48) & 8.90$\to$5.19 & 47.0 [35.2, 59.0] & 30.0$\to$62.3 ($+$32.3) & $+$33.0 / 0.0\% & 34.01$\to$21.17 & 38.9 [27.9, 51.0] & 95.0$\to$94.3 ($-$0.7) & $+$21.3 / 0.0\% \\
\textsc{HARP} NQ (35 / 22) & 1.96$\to$1.79 & 18.0 [3.4, 32.5] & 94.0$\to$92.7 ($-$1.3) & $+$8.3 / 7.5\% & 2.05$\to$1.84 & 20.3 [6.0, 35.4] & 83.7$\to$85.0 ($+$1.3) & $+$2.3 / 4.9\% \\
\textsc{HARP} HP (34 / 21) & 2.56$\to$2.54 & 1.2 [$-$21.1, 16.4] & 90.0$\to$89.3 ($-$0.7) & $+$10.0 / 0.0\% & 3.61$\to$2.79 & 31.4 [$-$0.6, 60.6] & 87.3$\to$87.3 ($+$0.0) & $+$1.7 / 0.0\% \\
\textsc{HARP} MS (24 / 25) & 1.60$\to$1.50 & 17.8 [8.5, 27.9] & 90.0$\to$90.7 ($+$0.7) & $+$4.7 / 0.9\% & 1.66$\to$1.56 & 15.1 [4.2, 29.4] & 85.3$\to$85.7 ($+$0.3) & $+$0.7 / 0.0\% \\
\bottomrule
\end{tabular}}
\caption{Cross-family paired non-interleaved cache-reused replication of \textsc{CIH-Shield-Gate} on \textbf{GLM-5.3} and \textbf{Qwen3.8-Flash} ($D{=}3$, $N{=}2{,}000$ bootstrap; modified queries in parentheses re-decoded; \textsc{HARP} rows run Gate independently on each victim's own 1-Query passages). On both families, \textbf{2/3} \textsc{HARP} suites (\textbf{3/4} incl.\ OverThink HP) have nominal ECR CIs $>0$ (benign overhead $\le 1.4\%$, $\le 0.7$\,pp AA shift).}
\label{tab:app_gate_3fam}
\end{table*}

\section{Cross-Family Judge Verification}
\label{sec:app_judge}

To validate AA and CP, we re-judged 600 stratified samples (seed~2026: 5 families $\times$ 3 datasets $\times$ 3 main methods $\times$ 12, plus 60 DeepSeek PoisonedRAG/Paradox) using DeepSeek-V4.1-Flash (\texttt{reasoning\_effort}${=}$\texttt{none}; $1/600$ AA, $0/600$ CP errors). \textbf{AA shows high inter-judge agreement} (not human gold): $96.2\%$, $\kappa{=}0.854$, primary $84.5\%$ vs.\ cross $84.3\%$ ($-0.17$\,pp; $[494,12,11,82]$), with no Qwen3.8 self-inflation ($97.2\%$, $\kappa{=}0.880$). By contrast, \textbf{CP shows one-sided strictness}: $74.3\%$, $\kappa{=}0.166$, $[424,1,153,22]$ (primary $70.8\%$ vs.\ cross $96.2\%$; $424/425$ pure vs.\ $22/175$ impure), with method-varying gaps ($16.1$--$29.4$\,pp main-3; $36.7/50.0$\,pp PoisonedRAG/Paradox); thus CP, SExc, and JExc remain secondary diagnostics (Table~\ref{tab:app_judge600}).

\begin{table*}[t]
\centering
\scriptsize
\setlength{\tabcolsep}{5.0pt}
\begin{tabular}{l|c|ccc|ccc}
\toprule
\textbf{Slice} & \textbf{$n$} & \textbf{AA agr.} & \textbf{AA $\kappa$} & \textbf{AA (P/C)} & \textbf{CP agr.} & \textbf{CP $\kappa$} & \textbf{CP (P/C)} \\
\midrule
Overall & 600 & 96.2\% & 0.854 & 84.5/84.3 & 74.3\% & 0.166 & 70.8/96.2 \\
\midrule
Contra-Rewrite & 180 & 96.6\% & 0.865 & 86.0/84.9 & 82.8\% & 0.165 & 81.1/97.2 \\
\textsc{CREEP}$^+$ & 180 & 95.0\% & 0.787 & 86.1/86.7 & 75.6\% & 0.224 & 70.6/95.0 \\
\textsc{HARP} & 180 & 96.7\% & 0.865 & 85.6/85.6 & 70.6\% & 0.132 & 67.2/96.7 \\
PoisonedRAG & 30 & 96.7\% & 0.911 & 73.3/76.7 & 63.3\% & 0.000 & 63.3/100.0 \\
Paradox & 30 & 96.7\% & 0.923 & 70.0/66.7 & 50.0\% & 0.138 & 40.0/90.0 \\
\midrule
DeepSeek-V4.1 & 168 & 95.8\% & 0.882 & 77.4/76.8 & 68.5\% & 0.128 & 64.9/96.4 \\
GLM-5.3 & 108 & 95.4\% & 0.712 & 91.7/90.7 & 73.1\% & 0.047 & 72.2/99.1 \\
Qwen3.8-Flash & 108 & 97.2\% & 0.880 & 86.0/86.9 & 85.2\% & 0.172 & 83.3/98.1 \\
GPT-6-Luna & 108 & 96.3\% & 0.825 & 88.0/88.0 & 97.2\% & 0.391 & 96.3/99.1 \\
Claude-5.5 & 108 & 96.3\% & 0.867 & 83.3/83.3 & 50.9\% & 0.140 & 40.7/88.0 \\
\bottomrule
\end{tabular}
\caption{600-sample cross-family judge audit ($n{=}600$ CP; $n{=}599$ AA due to 1 parse error in Contra-Rewrite on Qwen3.8): Primary (P, \texttt{Qwen3.8-Flash}) vs.\ Cross (C, DeepSeek-V4.1-Flash, \texttt{reasoning\_effort}${=}$\texttt{none}). Joint $\mathrm{AA}{\wedge}\mathrm{CP}$ on main-3: P = CR $71.5\%$, \textsc{CREEP}$^+$ $61.7\%$, \textsc{HARP} $58.9\%$; C = \textsc{HARP} $82.8\%$, CR $82.7\%$, \textsc{CREEP}$^+$ $81.7\%$. Judge-specific macro $\mathrm{JExcACR}$ on the 540 main-3 stratified audit: \textsc{HARP} exceeds \textsc{CREEP}$^+$ under both judges (P: $0.445$ vs.\ $0.403$; C: $0.743$ vs.\ $0.649$).}
\label{tab:app_judge600}
\end{table*}

\end{document}